\documentclass[letterpaper]{article}
\usepackage{aaai2026}
\nocopyright
\usepackage{times}
\usepackage{helvet}
\usepackage{courier}
\usepackage[hyphens]{url}
\usepackage{graphicx}
\usepackage{natbib}
\usepackage{caption}
\usepackage{booktabs}
\usepackage{tabularx}
\usepackage{amsmath}
\usepackage{amssymb}
\usepackage{listings}
\usepackage{tikz}
\usetikzlibrary{arrows.meta,positioning,shapes.geometric,fit,calc,backgrounds}
\definecolor{cMerlin}{HTML}{B85C24}
\definecolor{cMgct}{HTML}{E39A5E}
\definecolor{cBlind}{HTML}{5B3E99}
\definecolor{cInformed}{HTML}{9B85D0}
\definecolor{cSeq}{HTML}{37255C}
\definecolor{cSurv}{HTML}{2A9D7F}
\definecolor{cAdj}{HTML}{C8476E}
\definecolor{cInc}{HTML}{FFE27A}
\newcommand{\bryce}{BRYCE}
\newcommand{\bryceM}{\bryce\textsubscript{MERLIN}}
\newcommand{\bryceG}{\bryce\textsubscript{MedGemma}}
\newcommand{\mgB}{MedGemma}
\newcommand{\mgI}{MedGemma-informed}
\newcommand{\bryceB}{\bryce\textsubscript{BrainG3N}}

\title{Bayesian Models for Clinical Decisions over Multi-Modal Data in Oncology}

\author{Marija Pizurica\textsuperscript{\rm 1}\equalcontrib, Max Van Puyvelde\textsuperscript{\rm 1}\equalcontrib, Ibrahim Gulluk\textsuperscript{\rm 2}\equalcontrib, Olivier Gevaert\textsuperscript{\rm 1}}
\affiliations{\textsuperscript{\rm 1}Division of Computational Medicine, Department of Medicine, Stanford University\\
\textsuperscript{\rm 2}Department of Electrical Engineering, Stanford University}

\begin{document}
\maketitle

\begin{abstract}
Large language models (LLMs) are increasingly evaluated as clinical reasoners, but studies comparing them with Bayesian decision models and domain-specific foundation models are lacking. We propose \bryce{}, a small Bayesian network that integrates multimodal clinical modalities through modality-specific foundation models. We compare BRYCE with MedGemma in an agentic setup, where they are evaluated on two costly decisions in oncology: adjuvant pembrolizumab after surgery for clear-cell renal cell carcinoma (ccRCC), and standard or short-course chemoradiation for glioblastoma (GBM). They start from clinical parameters (e.g., stage/grade) and CT/MRI imaging where available, and decide whether further modalities are worth their price to improve prediction performance: virtual RNA, predicted from a digitized pathology slide (USD~25), or sequenced RNA (USD~1{,}500). Both agents receive the same evidence, harms and prices. Across all combinations of modalities, MedGemma predicts the clinical outcome less accurately than \bryce{} (on average, by 0.05 in AUC and 0.05 in C-index on TCGA). In addition, MedGemma overestimates the risk in both cancers: it treats 78\% of ccRCC patients against 30\%, and gives 99\% of GBM patients the short course against 26\%.  When it chooses which modalities to acquire, MedGemma's decisions cost USD~19.6k more per ccRCC patient than \bryce{}'s, and 2.1k more per GBM patient. While medical knowledge present within MedGemma enables it to predict clinical outcomes to a good extent, it cannot decide whom to treat or when a modality is worth paying for.
\end{abstract}

\begin{figure*}[t]
\centering
\resizebox{\textwidth}{!}{%
\newsavebox{\icReport}\sbox{\icReport}{\tikz[x=1mm, y=1mm, line width=0.4pt, baseline={([yshift=-0.6ex]current bounding box.center)}]{%
  \draw[fill=white] (0,0) rectangle (2.5,3.1); \foreach \y in {0.75,1.45,2.15} \draw[black!55] (0.5,\y) -- (2.0,\y);}}%
\newsavebox{\icCT}\sbox{\icCT}{\tikz[x=0.8mm, y=0.8mm, line width=0.4pt, baseline={([yshift=-0.6ex]current bounding box.center)}]{%
  \fill[black!55, rounded corners=0.2mm] (-1.3,-2.1) rectangle (1.3,-1.25);%
  \draw[black!75, fill=white] (0,0) circle (1.8); \fill[gray!45, even odd rule] (0,0) circle (1.4) (0,0) circle (0.85);%
  \draw[black!75, fill=gray!10] (0,0) circle (0.85);%
  \fill[black!55] (2.05,-2.1) -- (3.05,-2.1) -- (2.8,-0.8) -- (2.3,-0.8) -- cycle;%
  \fill[black!65, rounded corners=0.15mm] (-0.6,-0.8) rectangle (3.5,-0.42);%
  \fill[black!45, rounded corners=0.25mm] (0.1,-0.42) rectangle (2.55,0.08); \fill[black!45] (2.95,-0.12) circle (0.34);}}%
\newsavebox{\icSlide}\sbox{\icSlide}{\tikz[x=1mm, y=1mm, line width=0.4pt, baseline={([yshift=-0.6ex]current bounding box.center)}]{%
  \draw[fill=blue!3] (0,0) rectangle (3.4,1.5); \fill[gray!35] (0.08,0.08) rectangle (0.8,1.42);%
  \fill[pink!75!red!45] (2.15,0.75) ellipse (0.9 and 0.48);}}%
\newsavebox{\icRNA}\sbox{\icRNA}{\tikz[x=1mm, y=1mm, line width=0.5pt, baseline={([yshift=-0.6ex]current bounding box.center)}]{%
  \foreach \x in {0.45,1.35,2.25,3.15} \draw[black!35, line width=0.3pt] (\x,-0.45) -- (\x,0.45);%
  \draw[black!70] plot[smooth, domain=0:3.6, samples=25] (\x, {0.75*sin(deg(\x*1.745))});%
  \draw[black!40] plot[smooth, domain=0:3.6, samples=25] (\x, {-0.75*sin(deg(\x*1.745))});}}%
\newsavebox{\icLLM}\sbox{\icLLM}{\tikz[x=1mm, y=1mm, line width=0.4pt, baseline={([yshift=-0.6ex]current bounding box.center)}]{%
  \draw[fill=white, rounded corners=0.6mm] (0,0.7) rectangle (3.8,3.0); \fill[white] (0.75,0.75) -- (0.55,-0.15) -- (1.55,0.75) -- cycle;%
  \draw (0.75,0.7) -- (0.55,-0.15) -- (1.55,0.7); \foreach \x in {1.0,1.9,2.8} \fill[cBlind] (\x,1.85) circle (0.25);}}%
\newsavebox{\icNet}\sbox{\icNet}{\tikz[x=1mm, y=1mm, line width=0.35pt, baseline={([yshift=-0.6ex]current bounding box.center)}]{%
  \foreach \n/\p in {a/{(0,2.2)}, b/{(2.6,2.2)}} \node[circle, draw, fill=white, inner sep=0.5mm] (\n) at \p {};%
  \node[circle, draw, double, fill=cMerlin!25, inner sep=0.45mm] (c) at (1.3,0) {};%
  \draw[-{Stealth[length=0.7mm]}] (a) -- (c); \draw[-{Stealth[length=0.7mm]}] (b) -- (c);}}%
\providecommand{\inp}[1]{\par\noindent\hangindent=0.8em\hangafter=1\makebox[0.8em][l]{\textbullet}\textit{#1}:}%
\begin{tikzpicture}[font=\sffamily\scriptsize, >={Stealth[length=1.5mm]},
  execute at begin node={\hyphenpenalty=10000\exhyphenpenalty=10000},
  ink/.style={draw=black!85, line width=0.7pt},
  card/.style={ink, rectangle, rounded corners=2.5pt, fill=#1, align=left, inner sep=3pt},
  agent/.style={rectangle, rounded corners=2.5pt, draw=#1, line width=0.9pt, fill=#1!9, align=left, inner sep=3.5pt, anchor=north west, text width=7.9cm},
  bar/.style={rectangle, rounded corners=2.5pt, draw=#1, line width=0.9pt, fill=#1, text=white, font=\sffamily\small\bfseries,
    minimum height=7.5mm, minimum width=8.15cm, text width=7.8cm, align=left, inner xsep=5pt, anchor=north west},
  seg/.style={rectangle, rounded corners=2.5pt, draw=#1, line width=0.9pt, fill=#1!20, font=\sffamily\tiny, minimum height=7.5mm,
    minimum width=3.6cm, inner ysep=0.5mm, anchor=north east, align=center},
  pill/.style={rectangle, rounded corners=3pt, fill=#1, text=white, font=\sffamily\tiny\bfseries, inner xsep=3pt, inner ysep=1.3pt,
    text width=, minimum width=0pt, minimum height=0pt, align=center},
  chip/.style={rectangle, rounded corners=0.8pt, fill=#1, draw=black!85, line width=0.4pt, text width=, minimum width=2.5mm, minimum height=2.5mm, inner sep=0pt},
  head/.style={font=\sffamily\footnotesize\bfseries, anchor=south west, inner sep=0pt},
  flow/.style={->, line width=0.7pt, draw=black!70}]
  \newcommand{\chip}[1]{\raisebox{-0.25ex}{\tikz\node[chip=#1]{};}\ }
  \newcommand{\ev}[4]{\begin{minipage}[c]{1.38cm}\centering\tikz\node[pill=black!70]{#4};\\[3pt]#1\end{minipage}\hspace{3pt}%
    \begin{minipage}[c]{2.12cm}\raggedright\textbf{#2}\\[1pt]\textcolor{black!60}{#3}\end{minipage}}
  \node[bar=cBlind] (mg) at (5.0, 0) {MedGemma 27B};
  \node[seg=cBlind] at (mg.north east) {\usebox{\icLLM}\ reads text and 2D images};
  \node[agent=cBlind] (mgb) at ([yshift=-1.6mm]mg.south west) {%
    \chip{cBlind}\textbf{MedGemma}: one prompt
    \inp{clinical parameters} text
    \inp{imaging} 3 CT slices, or T1c and FLAIR at 3 MRI levels
    \inp{virtual, measured RNA} programme z-scores, text};
  \node[agent=cInformed] (mgi) at ([yshift=-1.3mm]mgb.south west) {%
    \chip{cInformed}\textbf{MedGemma-informed}: also TCGA event rates and modality AUCs};
  \node[bar=cMerlin] (bn) at ([yshift=-3.6mm]mgi.south west) {\bryce{}};
  \node[seg=cMerlin] at (bn.north east) {\usebox{\icNet}\ Bayesian network, learned on TCGA};
  \node[agent=cMerlin] (bm) at ([yshift=-1.6mm]bn.south west) {%
    \chip{cMerlin}\textbf{\bryceM{}, \bryceB{}}: one network over probe scores
    \inp{clinical parameters} network nodes
    \inp{imaging} probe on MERLIN (CT) or BrainG3N (MRI) volume features
    \inp{virtual, measured RNA} probes on programme z-scores};
  \node[agent=cMgct] (bg) at ([yshift=-1.3mm]bm.south west) {%
    \chip{cMgct}\textbf{\bryceG{}}: the same, except the imaging probe reads MedGemma 27B's own features of the same slices};
  \coordinate (mid) at ($(mg.north)!0.5!(bg.south)$);
  \begin{scope}[on background layer]
    \node[rectangle, rounded corners=4pt, draw=cBlind!55, line width=0.6pt, fill=cBlind!3, fit=(mg)(mgb)(mgi), inner sep=3pt] (gmg) {};
    \node[rectangle, rounded corners=4pt, draw=cMerlin!55, line width=0.6pt, fill=cMerlin!3, fit=(bn)(bm)(bg), inner sep=3pt] (gbn) {};
  \end{scope}
  \matrix (evm) [matrix anchor=west, row sep=1.6mm, inner sep=0pt, nodes={card=black!3, anchor=center}] at (0, 0 |- mid) {
    \node (ev0) {\ev{\scalebox{1.6}{\usebox{\icReport}}}{clinical parameters}{stage, grade; GBM: age, MGMT}{given}}; \\
    \node (ev1) {\ev{\scalebox{1.5}{\usebox{\icCT}}}{imaging}{CT of the kidney, or brain MRI}{given}}; \\
    \node (ev2) {\ev{\shortstack{\scalebox{1.5}{\usebox{\icSlide}}\\[1pt]$\downarrow$\\[1pt]\scalebox{1.5}{\usebox{\icRNA}}}}{virtual RNA}{from the H\&E slide; 18 or 5 programme z-scores}{USD~25}}; \\
    \node (ev3) {\ev{\scalebox{1.5}{\usebox{\icRNA}}}{measured RNA}{RNA-seq; 19 or 20 programme z-scores}{USD~1{,}500}}; \\
  };
  \node[head] at ([yshift=1.6mm]evm.north west) {Multimodal evidence};
  \coordinate (fx) at ([xshift=4.5mm]ev0.east);
  \draw[line width=0.7pt, draw=black!70] (fx |- ev0.east) -- (fx |- ev3.east);
  \foreach \i in {0,...,3} \draw[line width=0.7pt, draw=black!70] (ev\i.east) -- (fx |- ev\i.east);
  \draw[line width=0.7pt, draw=black!70] (fx |- gmg.west) -- (fx |- gbn.west);
  \foreach \b in {gmg, gbn} \draw[flow] (fx |- \b.west) -- (\b.west);
  \matrix (tm) [matrix anchor=west, row sep=1.3mm, inner sep=0pt, nodes={card=white, text width=4.0cm, anchor=center}] at (14.35, 0 |- mid) {
    \node (t1) {\textbf{(i) Direct}: risk of the event (recurrence in 3 years; GBM: death in 1 year) and the action, from a given set of evidence}; \\
    \node (t2) {\textbf{(ii) Sequential}: imaging given $\to$ order virtual RNA? $\to$ order measured RNA? $\to$ action}; \\
    \node[fill=black!3] (t3) {\textbf{Scored by} AUC, C-index, log-loss and harm; spend + harm}; \\[3.1mm]%
    \node[card=black!3, draw=black!45] (t4) {\textbf{Sensitivity}: modality prices (virtual RNA USD~5--100, measured RNA USD~100--3{,}000); MedGemma 1.5-4B (supplement)}; \\
  };
  \begin{scope}[on background layer]\node[rectangle, rounded corners=3pt, draw=black!45, line width=0.6pt, dashed, fit=(t1)(t3), inner sep=4pt] (tasks) {};\end{scope}
  \node[head] at ([yshift=1.6mm]evm.north -| tasks.west) {Tasks (same harms, prices)};
  \coordinate (join) at ([xshift=-4mm]tasks.west);
  \draw[line width=0.9pt, draw=cBlind] (gmg.east) -- (gmg.east -| join) -- (join);
  \draw[line width=0.9pt, draw=cMerlin] (gbn.east) -- (gbn.east -| join) -- (join);
  \draw[flow, line width=0.9pt] (join) -- (tasks.west);
\end{tikzpicture}
}
\caption{Study design: four agents on the same evidence (left; prices are those of the sequential task). MedGemma 27B reads the evidence in a prompt, without (\mgB{}) or with the training cohort's event rates and modality AUCs (\mgI{}). \bryce{} reads each modality through a probe, a logistic model learned on TCGA training patients that turns the modality into a score. The two BRYCE versions differ only in the imaging probe: on foundation-model features of the volume (\bryceM{}, \bryceB{}) or on MedGemma 27B's image features of the slices MedGemma sees (\bryceG{}).}
\label{fig:design}
\end{figure*}
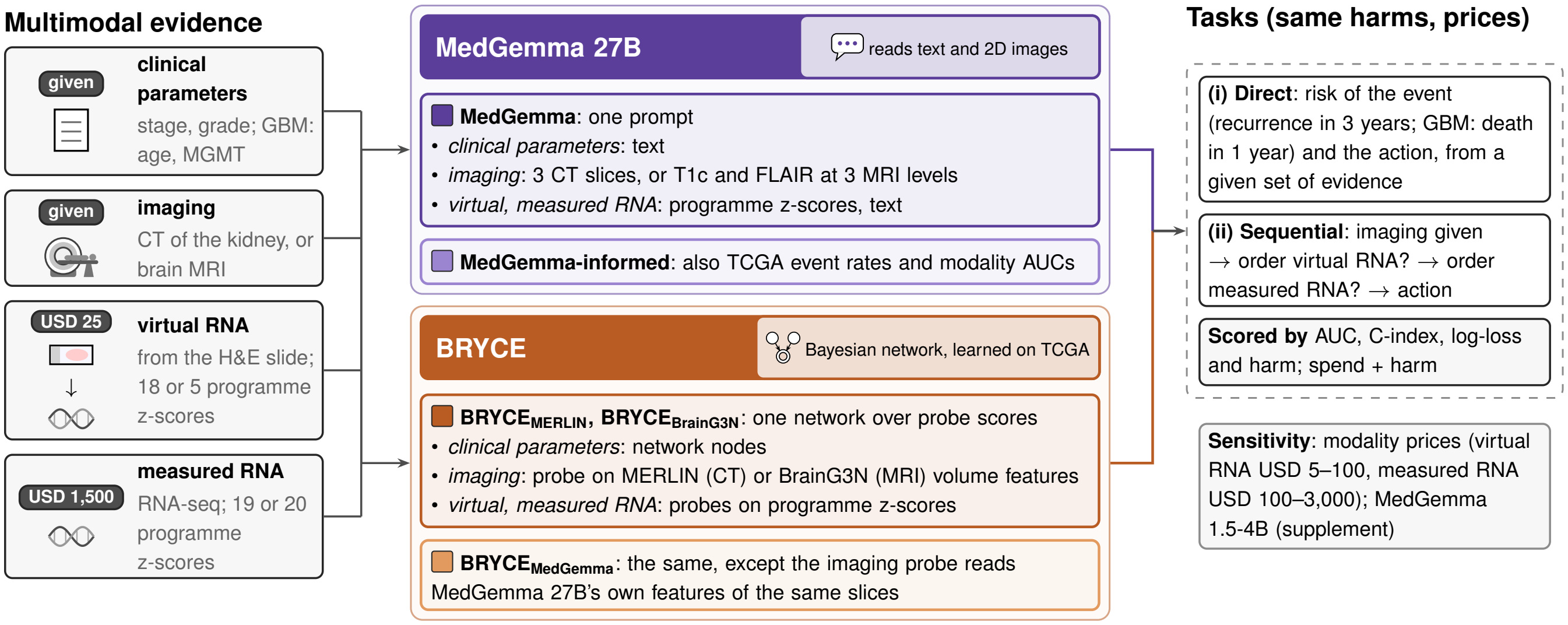

\section{Introduction}
Treatment after cancer surgery often hinges on a risk that is uncertain and costly to misjudge. For example, after nephrectomy for clear-cell renal cell carcinoma (ccRCC), one year of pembrolizumab prolongs disease-free and overall survival in patients at increased risk of recurrence, for whom guidelines recommend the treatment \citep{choueiri2021keynote564,choueiri2024os,bedke2025eau}. However, most treated patients will not have a recurrence yet they still bear the drug's side effects, with severe (grade $\geq$3) adverse events in 32\% of patients on pembrolizumab against 18\% on placebo \citep{choueiri2021keynote564}. Additionally, a year of the drug costs about USD~111{,}000. Patients with IDH-wildtype glioblastoma (GBM) receive radiotherapy with temozolomide, either the standard 6-week course \citep{stupp2005tmz} or a 3-week short course \citep{perry2017short} for patients unlikely to live long enough to benefit from the full dose \citep{roa2004abbreviated,khan2020cochrane}. In both cancers, the decision rests on an individual risk estimate.

Several tests could improve these decisions, at very different costs. Clinical parameters sort patients only into a few risk groups \citep{leibovich2003}, and the preoperative CT or MRI is available for every patient. Molecular profiling captures more of the tumor's biology, but RNA sequencing typically takes days to weeks to arrive, costs about USD~1{,}500, and is not part of routine clinical care. The H\&E slide of the resected tumor, in contrast, is collected in routine clinical practice, and is turning into a scalable data source through the use of AI modeling on digital pathology images. For example, deep learning models are being developed that predict the tumor transcriptome from these pathology images \citep{schmauch2020deep,alsaafin2023learning,pizurica2024sequoia}: such \emph{virtual RNA} is emerging as a cost-efficient estimate of gene expression. These models however are still at an early stage: only part of the transcriptome is predicted well, and models have mostly been evaluated against measured expression and in retrospective risk stratification, not for clinical decisions. Whether virtual RNA can stand in for measured RNA in a priced decision, for a learned model or for an LLM, has to our knowledge not been tested. A useful decision support system thus must address two issues: whom to treat, and which modalities are worth their cost.

Here, we evaluate two such decision models. As a first model, we consider a Bayesian network \citep{pearl1988,koller2009pgm,daemen2007integration, gevaert2006predicting} that is learned on the cohort and gives calibrated probabilities, an exact account of what each input contributed, and the expected value of each further modality \citep{howard1966voi}. We compare this model to a generalist medical LLM, specifically MedGemma \citep{sellergren2025medgemma,sellergren2026medgemma15}, which reads text and images directly and brings broad medical knowledge. Medical LLMs are increasingly presented as clinical reasoners \citep{singhal2023medpalm,tu2024medpalmm}. However, they are rarely compared with a model learned for this task on the same patients, data and their costs, so it remains unclear whether their weaknesses lie in perception, in reasoning, or in decision making.

We name the Bayesian network \bryce{} (Bayesian Recommendation sYstem for Clinical dEcisions) and compare it as a decision agent to MedGemma in ccRCC and GBM, on the same patients, modalities, harms and costs (Figure~\ref{fig:design}). Our contributions are threefold:
\begin{enumerate}
\item \textbf{A controlled comparison of a medical LLM and a Bayesian model using modality-specific foundation models as decision agents}. We evaluate outcome prediction, calibration, the expected harm of their treatment decisions, and the modalities they acquire at a given price. \bryce{} generally predicts the clinical outcome better than MedGemma, on average by 0.05 in AUC and 0.05 in C-index across all combinations of modalities. In addition, MedGemma overestimates the risk and over-treats, and when it chooses which modalities to acquire, its spend plus harm is higher than that of \bryce{}, by 44\% on average over the two cancers.
\item \textbf{Virtual RNA in a priced decision}. We find that RNA predicted from the H\&E slide can largely stand in for sequenced RNA for \bryce{}, at USD~25 against 1{,}500: it raises \bryce{}'s AUC about as much as measured RNA, but it does not help MedGemma.
\item \textbf{Faithfulness}. We find that MedGemma's stated rationales only partly match what drives its predictions. Against \bryce{}'s exact contribution of each input, and under counterfactual edits of single inputs, MedGemma's probability does not change for 23\% (ccRCC) and 16\% (GBM) of the edits that change \bryce{}'s prediction.
\end{enumerate}

\section{Related Work}
\paragraph{Medical LLMs and agents.} Medical LLMs increasingly reach expert-level scores on licensing-exam questions \citep{singhal2025medpalm2}, and multimodal LLMs are emerging that can handle medical images \citep{tu2024medpalmm,sellergren2025medgemma} and genomic data \citep{tu2024medpalmm}. Beyond answering single questions, LLMs are now also being evaluated as agents that carry out biomedical tasks over multiple steps \citep{huang2026autonomous}. In oncology, an LLM agent with access to specialized oncology tools gave 87\% of the expected answers on simulated patient cases, compared with 30\% for the same LLM without these tools \citep{ferber2025development}. More recently, an autonomous agent in a simulated health record took patient histories, ordered and interpreted tests and planned treatment, and diagnosed more accurately than physicians \citep{ferber2026towards}. However, some studies also show important limitations. In a simulated clinical workflow, LLMs diagnosed patients worse than physicians, did not follow guidelines and were sensitive to the order of information \citep{hager2024clinical}. In addition, most studies of clinical agents rely on simulated data, and few have been validated across centers \citep{yu2026multimodalagents}. Importantly, these evaluations focus on the accuracy of an answer, a diagnosis or a treatment plan, but rarely assess whether a stated risk is calibrated, what a wrong decision costs, or whether the acquired information was worth its price. Here, we address all three: we compare the calibration of MedGemma's risks with that of \bryce{}, a Bayesian network learned on the same patients' data, factor in the cost of a wrong decision, and the cost of each modality in an information-gathering task in which its value can be computed exactly.

\paragraph{Multimodal prognosis.} In multimodal oncology, each modality is typically first encoded by a modality-specific model, and these are increasingly self-supervised foundation models. Examples include UNI, Virchow2 and Prov-GigaPath for pathology \citep{chen2024uni,zimmermann2024virchow2,xu2024gigapath}, MERLIN for CT, which was trained on CT examinations together with their radiology reports and diagnosis codes \citep{blankemeier2024merlin}, and BrainG3N for brain MRI \citep{braing3n}. The resulting representations can then be fused at different stages: early, by combining the inputs or their features in a single model; at an intermediate level, by training a joint model whose loss also updates each modality's encoder; or late, by combining the outputs of separate models \citep{lipkova2022multimodal,steyaert2023multimodal}. For example, fusing histology and genomic data has been shown to stratify patients better than either modality alone \citep{chen2022pathomic,chen2022pancancer}. While studies in multimodal oncology have mostly focused on fusing modalities to improve prediction, often within one end-to-end model, much less attention has been given to how modality-specific foundation models can be combined with an explicit probabilistic model of the decision, which states what each modality adds and whether it is worth its cost. In this work, we use the foundation models as fixed feature extractors, with simple probes in a small Bayesian network with a fixed structure based on expert knowledge of causal relations.

\section{Datasets and Pre-processing}
\paragraph{ccRCC.} After nephrectomy, patients with ccRCC either undergo surveillance or receive one year of adjuvant pembrolizumab. The outcome we predict is recurrence within 3 years. We use non-metastatic ccRCC from two cohorts: TCGA-KIRC \citep{tcga2013kirc}, with 456 patients (303 with known 3-year outcome, including 63 with a recurrence) and CPTAC-CCRCC \citep{clark2019cptac,li2023ccrcc}, with 200 patients (101 with known outcome, including 31 recurrences). In TCGA-KIRC, a recurrence is an event of the TCGA-CDR progression-free interval \citep{liu2018cdr}: any new tumor (a recurrence, a metastasis or a new primary) or death with tumor. In CPTAC-CCRCC, it is a recurrence or progression, which the Genomic Data Commons records together. As clinical parameters we include stage and grade, which predict the risk of recurrence \citep{leibovich2003} and eligibility for adjuvant pembrolizumab \citep{choueiri2021keynote564}.

\paragraph{GBM.} After resection of an IDH-wildtype GBM, patients receive either standard (60\,Gy in 30 fractions) or short-course (40\,Gy in 15 fractions) radiotherapy, both with temozolomide. Here, the outcome is death within 1 year. We use TCGA-GBM \citep{brennan2013gbm}, with 579 patients, of whom 497 have a known 1-year outcome, including 228 deaths, and CPTAC-GBM \citep{wang2021cptacgbm,liu2024gbm}, with 199 patients, of whom 182 have a known outcome, including 69 deaths. The clinical parameters are MGMT promoter methylation, the strongest predictor of outcome \citep{stupp2009five}, and age, which also guides the choice of the short course \citep{roa2004abbreviated,perry2017short}.

\paragraph{Cohorts.} For TCGA, we report results from five-fold cross-validation, and metrics are computed on the pooled held-out predictions. CPTAC serves as an external test set, for which the probes and \bryce{} are learned on all of TCGA. Patients without an event followed for less than the horizon have no outcome: \bryce{} still learns from them, and the C-index includes them, but no other metric does.

\paragraph{Imaging.} Our imaging data consists of the preoperative contrast CT in ccRCC, cropped to the kidney, and the preoperative brain MRI in GBM, with four sequences (T1, post-contrast T1 (T1c), T2 and FLAIR). \bryce{} reads each volume through a modality-specific foundation model. For the CT, we use MERLIN, a 3D vision-language model trained on abdominal CT scans and radiology reports \citep{blankemeier2024merlin}, and for the MRI, BrainG3N, a foundation model of 3D brain MRI that embeds all four sequences \citep{braing3n}. MedGemma 27B, in contrast, was trained on 2D images rather than volumes \citep{sellergren2025medgemma}. We therefore give it the slices that are most likely to show the tumor: for the CT, the 3 axial slices where the right kidney, the left kidney and both kidneys together are widest, and for the MRI, the 3 axial levels where the FLAIR abnormality is largest, each shown as a T1c and a FLAIR image. The image features that MedGemma 27B itself extracts from these slices serve as a third imaging representation, for \bryceG{}. Finally, MedGemma 1.5-4B can read volumes as series of axial slices \citep{sellergren2026medgemma15}; we evaluate it in the supplement.

\paragraph{RNA.} Measured RNA is the RNA-seq of the tumor, as log2(FPKM-UQ\,+\,1) from the Genomic Data Commons. Virtual RNA is the same quantity, predicted from the H\&E slide by SEQUOIA \citep{pizurica2024sequoia} from features of the UNI pathology foundation model \citep{chen2024uni}. To give all agents the same numbers, we summarize both profiles as gene-programme z-scores, standardized within each cohort: 19 programmes in ccRCC and 20 in GBM, from the MSigDB Hallmark gene sets \citep{liberzon2015hallmark}, cell-type markers \citep{newman2015cibersort} and disease-specific signatures \citep{motzer2020immotion151,verhaak2010gbm} (Supplementary Table S5). Virtual RNA uses only genes that SEQUOIA predicts with a correlation of at least 0.3, leaving 18 programmes in ccRCC and 5 in GBM.

\paragraph{Harms and prices.} We express the consequences of each decision in US dollars, following the net-benefit approach of cost-effectiveness analysis \citep{stinnett1998net} in monetary terms, which values health effects in quality-adjusted life-years (QALYs) at a willingness-to-pay per QALY and adds the costs. The harm of an action is its loss compared with the better action for the patient's actual outcome, and it is the same for all agents. In ccRCC, the harm of adjuvant pembrolizumab without a later recurrence is a year of the drug, USD~111{,}000 \citep{nice2022ta830}, a lower bound since it omits side effects, and the harm of surveillance before a recurrence is the missed benefit of adjuvant therapy, USD~276{,}000 \citep{schur2024ce}. In GBM, the harm of the standard course when death occurs within 1 year is USD~10{,}000, and that of the short course for a patient alive at 1 year is USD~19{,}000 \citep{roa2004abbreviated,bleehen1991mrc}. Adjuvant therapy therefore has the lower expected harm above a recurrence risk of 28.7\%, and the short course above a risk of death of 66\% \citep{pauker1980threshold}. Supplementary Tables S6 and S7 derive each harm from its sources. The imaging is standard care \citep{ljungberg2022eau,weller2021eano}, so it costs nothing extra. Virtual RNA costs USD~25 and measured RNA USD~1{,}500, and we repeat the ccRCC sequential task over a range of prices.

\section{Methods}
Our comparison has three parts: \bryce{}, a Bayesian network learned from the probe scores (Figure~\ref{fig:network}), MedGemma agents prompted with the same patients and costs, and a study design of four agents with shared metrics (Figure~\ref{fig:design}).

\subsection{The Bayesian Network, \bryce{}}
\begin{figure}[t]
\centering
\resizebox{\columnwidth}{!}{%
\begin{tikzpicture}[
  >={Stealth[length=1.6mm]}, font=\sffamily\scriptsize,
  hid/.style={circle, draw=black!85, line width=0.7pt, fill=white, minimum size=8.5mm, inner sep=1.2pt, align=center},
  obs/.style={rectangle, rounded corners=2.5pt, draw=black!85, line width=0.7pt, fill=black!5, minimum height=5.5mm, inner sep=2pt, align=center},
  outcome/.style={circle, draw=black!85, line width=0.6pt, double, fill=cMerlin!10, minimum size=12.5mm, inner sep=1.2pt, align=center, font=\sffamily\scriptsize\bfseries},
  dec/.style={rectangle, rounded corners=1pt, draw=black!85, line width=0.7pt, fill=white, minimum size=7mm, align=center},
  util/.style={diamond, draw=black!85, line width=0.7pt, fill=white, aspect=1.4, inner sep=1pt, align=center},
  e/.style={->, line width=0.6pt, draw=black!70}]
  \node[obs] (grade) at (0.0, 3.1) {grade\\G1--2 / G3 / G4};
  \node[obs] (stage) at (3.9, 3.1) {T stage\\T1 / T2 / T3--4};
  \node[outcome] (rec) at (1.95, 1.85) {recurrence\\$\le$3 y};
  \node[hid] (rna) at (-0.25, 0.25) {measured\\RNA signal};
  \node[hid] (wsi) at (1.95, 0.25) {virtual\\RNA signal};
  \node[hid] (ct)  at (4.15, 0.25) {CT\\signal};
  \node[obs] (orna) at (-0.25, -1.05) {measured RNA\\score (USD 1,500)};
  \node[obs] (owsi) at (1.95, -1.05) {virtual RNA\\score (USD 25)};
  \node[obs] (oct)  at (4.15, -1.05) {CT\\score (USD 0)};
  \node[dec] (d) at (5.95, 2.6) {adjuvant\\or not};
  \node[util] (h) at (5.95, 1.2) {harm};
  \draw[e] (stage) -- (rec); \draw[e] (grade) -- (rec);
  \draw[e] (rec) -- (rna); \draw[e] (rec) -- (wsi); \draw[e] (rec) -- (ct);
  \draw[e] (grade) to[bend right=18] (rna); \draw[e] (grade) to[bend right=12] (wsi);
  \draw[e] (stage) to[bend left=12] (ct);
  \draw[e] (rna) -- (wsi); \draw[e] (wsi) -- (ct);
  \draw[e] (rna) -- (orna); \draw[e] (wsi) -- (owsi); \draw[e] (ct) -- (oct);
  \draw[e] (rec) to[bend right=10] (h); \draw[e] (d) -- (h);
\end{tikzpicture}
}
\caption{\bryce{} for ccRCC; in GBM, age and MGMT take the place of stage and grade, the MRI that of the CT. Shaded: observed (the clinical parameters always; each modality's score when acquired, with its price). White circles: hidden signals. Double circle: the outcome. Square: the decision; diamond: its harm. A modality's signal is the training-cohort third of its probe score; the chain measured RNA $\to$ virtual RNA $\to$ imaging lets one modality stand in for another.}
\label{fig:network}
\end{figure}
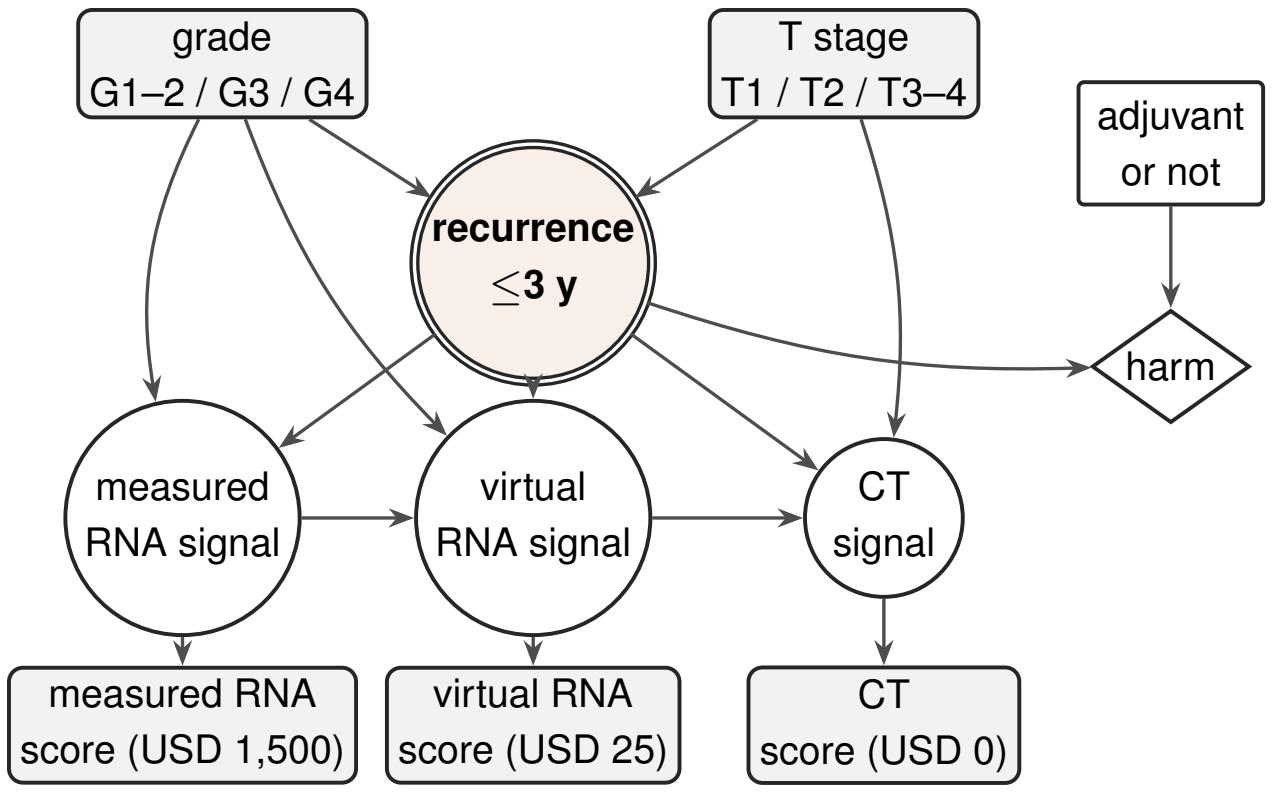
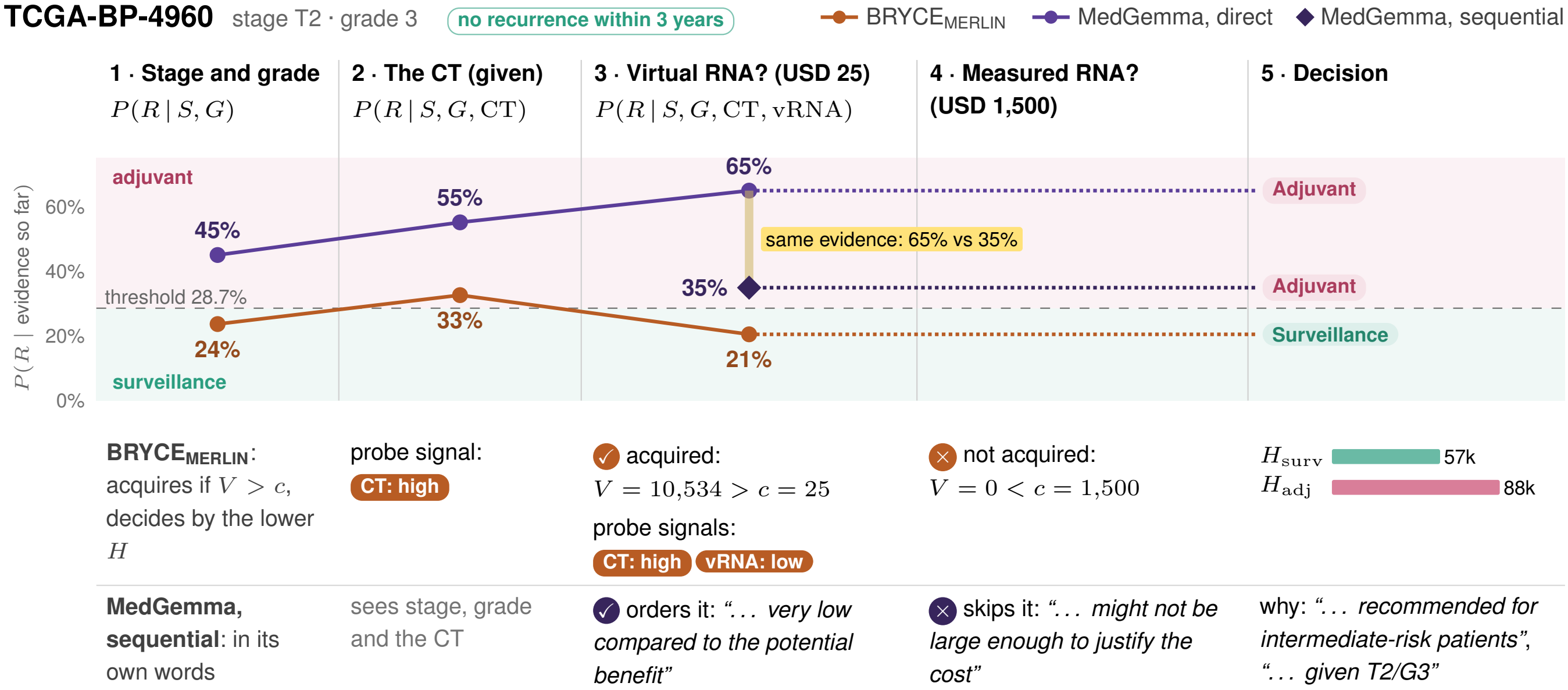
\begin{figure*}[t]
\centering
\resizebox{\textwidth}{!}{\begingroup\setlength{\fboxsep}{1pt}%
\begin{tikzpicture}[font=\sffamily\scriptsize, execute at begin node={\hyphenpenalty=10000\exhyphenpenalty=10000},
  pill/.style={rectangle, rounded corners=3.5pt, inner xsep=3pt, inner ysep=1.2pt, font=\sffamily\tiny\bfseries, text width=, minimum width=0pt, minimum height=0pt, align=center}]
  \node[anchor=north west, inner sep=0pt] at (0, 1.45) {\small\bfseries TCGA-BP-4960};
  \node[anchor=north west, inner sep=0pt, text=black!60] at (2.45, 1.42) {stage T2 \textperiodcentered{} grade 3 \quad
    \tikz[baseline=(t.base)]\node[pill, draw=cSurv!60, text=cSurv] (t) {no recurrence within 3 years};};
  \node[anchor=north east, inner sep=0pt, text=black!75] at (16.75, 1.42) {\tikz[baseline=-0.6ex]{\draw[cMerlin, line width=1.1pt] (0,0) -- (0.4,0); \fill[cMerlin] (0.2,0) circle (0.07);}\ \bryceM{}\quad \tikz[baseline=-0.6ex]{\draw[cBlind, line width=1.1pt] (0,0) -- (0.4,0); \fill[cBlind] (0.2,0) circle (0.07);}\ MedGemma, direct\quad \tikz[baseline=-0.6ex]{\fill[cSeq] (0,0) +(0,0.1) -- +(0.1,0) -- +(0,-0.1) -- +(-0.1,0) -- cycle;}\ MedGemma, sequential};
  \node[anchor=north west, inner sep=1pt, text width=2.40cm, align=flush left, font=\sffamily\scriptsize\bfseries] at (1.10, 0.85) {1 \textperiodcentered\ Stage and grade\\[1pt]{\mdseries $P(R\,|\,S,G)$}};
  \node[anchor=north west, inner sep=1pt, text width=2.40cm, align=flush left, font=\sffamily\scriptsize\bfseries] at (3.70, 0.85) {2 \textperiodcentered\ The CT (given)\\[1pt]{\mdseries $P(R\,|\,S,G,\mathrm{CT})$}};
  \node[anchor=north west, inner sep=1pt, text width=3.40cm, align=flush left, font=\sffamily\scriptsize\bfseries] at (6.30, 0.85) {3 \textperiodcentered\ Virtual RNA? (USD~25)\\[1pt]{\mdseries $P(R\,|\,S,G,\mathrm{CT},\mathrm{vRNA})$}};
  \node[anchor=north west, inner sep=1pt, text width=3.35cm, align=flush left, font=\sffamily\scriptsize\bfseries] at (9.90, 0.85) {4 \textperiodcentered\ Measured RNA? (USD~1{,}500)};
  \node[anchor=north west, inner sep=1pt, text width=3.20cm, align=flush left, font=\sffamily\scriptsize\bfseries] at (13.45, 0.85) {5 \textperiodcentered\ Decision};
  \fill[cSurv!7] (1.0, -2.80) rectangle (16.75, -1.81);
  \fill[cAdj!7] (1.0, -1.81) rectangle (16.75, -0.20);
  \node[anchor=north west, font=\sffamily\tiny\bfseries, text=cAdj!85!black] at (1.05, -0.20) {adjuvant};
  \node[anchor=south west, font=\sffamily\tiny\bfseries, text=cSurv] at (1.05, -2.80) {surveillance};
  \foreach \v in {0, 20, 40, 60} {\node[anchor=east, text=black!55, font=\sffamily\tiny] at (1.0, {-2.8000000000000003 + \v / 75 * 2.6}) {\v\%};}
  \draw[black!55, dashed] (1.0, -1.81) -- (16.75, -1.81);
  \node[anchor=south west, inner sep=1pt, text=black!60, font=\sffamily\tiny] at (1.05, -1.81) {threshold 28.7\%};
  \node[rotate=90, anchor=south, text=black!60, font=\sffamily\tiny] at (0.45, -1.59) {$P(R \mid \text{evidence so far})$};
  \foreach \x in {3.60, 6.20, 9.80, 13.35} \draw[black!18] (\x, 0.85) -- (\x, -2.80);
  \draw[cMerlin, line width=1.1pt] (2.30, -1.98) -- (4.90, -1.67) -- (8.00, -2.09);
  \draw[cMerlin, line width=1.1pt, densely dotted] (8.00, -2.09) -- (13.45, -2.09);
  \fill[cMerlin] (2.30, -1.98) circle (0.085); \node[below=1.5pt, font=\sffamily\scriptsize\bfseries, text=cMerlin!80!black] at (2.30, -1.98) {24\%};
  \fill[cMerlin] (4.90, -1.67) circle (0.085); \node[below=1.5pt, font=\sffamily\scriptsize\bfseries, text=cMerlin!80!black] at (4.90, -1.67) {33\%};
  \fill[cMerlin] (8.00, -2.09) circle (0.085); \node[below=1.5pt, font=\sffamily\scriptsize\bfseries, text=cMerlin!80!black] at (8.00, -2.09) {21\%};
  \node[pill, fill=cSurv!16, text=cSurv!85!black, anchor=west] at (13.50, -2.09) {Surveillance};
  \draw[cBlind, line width=1.1pt] (2.30, -1.24) -- (4.90, -0.89) -- (8.00, -0.55);
  \draw[cBlind, line width=1.1pt, densely dotted] (8.00, -0.55) -- (13.45, -0.55);
  \fill[cBlind] (2.30, -1.24) circle (0.085); \node[above=1.5pt, font=\sffamily\scriptsize\bfseries, text=cBlind!65!black] at (2.30, -1.24) {45\%};
  \fill[cBlind] (4.90, -0.89) circle (0.085); \node[above=1.5pt, font=\sffamily\scriptsize\bfseries, text=cBlind!65!black] at (4.90, -0.89) {55\%};
  \fill[cBlind] (8.00, -0.55) circle (0.085); \node[above=1.5pt, font=\sffamily\scriptsize\bfseries, text=cBlind!65!black] at (8.00, -0.55) {65\%};
  \node[pill, fill=cAdj!16, text=cAdj!85!black, anchor=west] at (13.50, -0.55) {Adjuvant};
  \draw[cSeq, line width=1.1pt, densely dotted] (8.00, -1.59) -- (13.45, -1.59);
  \draw[cInc!80!black, line width=2.6pt, opacity=0.55] (8.00, -0.55) -- (8.00, -1.59);
  \node[fill=cInc, inner sep=1.5pt, font=\sffamily\tiny, rounded corners=1pt, anchor=west] at (8.12, -1.07) {same evidence: 65\% vs 35\%};
  \fill[cSeq] (8.00, -1.59) +(0, 0.13) -- +(0.13, 0) -- +(0, -0.13) -- +(-0.13, 0) -- cycle; \node[left=3pt, font=\sffamily\scriptsize\bfseries, text=cSeq] at (8.00, -1.59) {35\%}; \node[pill, fill=cAdj!16, text=cAdj!85!black, anchor=west] at (13.50, -1.59) {Adjuvant};
  \node[anchor=north west, inner sep=0pt, text width=2.35cm, align=flush left, text=black!75] at (1.10, -3.25) {\textbf{\bryceM{}}: acquires if $V > c$, decides by the lower $H$};
  \node[anchor=north west, inner sep=0pt, text width=2.30cm, align=flush left] at (3.72, -3.25) {probe signal: \tikz[baseline=(q.base)]\node[pill, fill=cMerlin, text=white] (q) {CT: high};};
  \node[anchor=north west, inner sep=0pt, text width=3.30cm, align=flush left] at (6.32, -3.25) {\tikz[baseline=(k.base)]\node[circle, fill=cMerlin, text=white, inner sep=0.4pt, minimum size=2.6mm, text width=, align=center, font=\sffamily\tiny\bfseries] (k) {$\checkmark$};\ acquired: $V = 10{,}534 > c = 25$\\[2pt]probe signals: \tikz[baseline=(q.base)]\node[pill, fill=cMerlin, text=white] (q) {CT: high};\,\tikz[baseline=(q.base)]\node[pill, fill=cMerlin, text=white] (q) {vRNA: low};};
  \node[anchor=north west, inner sep=0pt, text width=3.25cm, align=flush left] at (9.92, -3.25) {\tikz[baseline=(k.base)]\node[circle, fill=cMerlin, text=white, inner sep=0.4pt, minimum size=2.6mm, text width=, align=center, font=\sffamily\tiny\bfseries] (k) {$\times$};\ not acquired: $V = 0 < c = 1{,}500$};
  \node[anchor=west, inner sep=0pt] at (13.47, -3.40) {$H_\mathrm{surv}$}; \fill[cSurv!70, rounded corners=0.6pt] (14.25, -3.48) rectangle ++(1.16, 0.16); \node[anchor=west, inner sep=1pt, font=\sffamily\tiny] at (15.41, -3.40) {57k};
  \node[anchor=west, inner sep=0pt] at (13.47, -3.73) {$H_\mathrm{adj}$}; \fill[cAdj!70, rounded corners=0.6pt] (14.25, -3.81) rectangle ++(1.80, 0.16); \node[anchor=west, inner sep=1pt, font=\sffamily\tiny] at (16.05, -3.73) {88k};
  \draw[black!15] (1.00, -4.78) -- (16.75, -4.78);
  \node[anchor=north west, inner sep=0pt, text width=2.35cm, align=flush left, text=black!75] at (1.10, -4.90) {\textbf{MedGemma, sequential}: in its own words};
  \node[anchor=north west, inner sep=0pt, text width=2.30cm, align=flush left] at (3.72, -4.90) {\textcolor{black!55}{sees stage, grade and the CT}};
  \node[anchor=north west, inner sep=0pt, text width=3.30cm, align=flush left] at (6.32, -4.90) {\tikz[baseline=(k.base)]\node[circle, fill=cSeq, text=white, inner sep=0.4pt, minimum size=2.6mm, text width=, align=center, font=\sffamily\tiny\bfseries] (k) {$\checkmark$};\ orders it: \textit{``\ldots{} very low compared to the potential benefit''}};
  \node[anchor=north west, inner sep=0pt, text width=3.25cm, align=flush left] at (9.92, -4.90) {\tikz[baseline=(k.base)]\node[circle, fill=cSeq, text=white, inner sep=0.4pt, minimum size=2.6mm, text width=, align=center, font=\sffamily\tiny\bfseries] (k) {$\times$};\ skips it: \textit{``\ldots{} might not be large enough to justify the cost''}};
  \node[anchor=north west, inner sep=0pt, text width=3.10cm, align=flush left] at (13.47, -4.90) {why: \textit{``\ldots{} recommended for intermediate-risk patients''}, \textit{``\ldots{} given T2/G3''}};
\end{tikzpicture}\endgroup
}
\caption{Decision models on one TCGA ccRCC patient. Top: the probability of recurrence $R$ after each result, given all the evidence so far (stage $S$, grade $G$, then the CT and virtual RNA), over the action with the lower expected harm (surveillance below 28.7\%). No answer uses measured RNA, so each probability carries over to the decision (dotted). For the direct MedGemma task, we use one prompt per set of evidence, and in the sequential task, one dialogue that ends with a single estimate on the evidence of step 3 (diamond). Below: \bryceM{}'s probe signals at each step, and why each agent acquires, skips and decides. For \bryceM{}, the expected saving $V$ against the price $c$, in USD (Equation~\ref{eq:voi}), and the expected harm $H$ of each action, in USD 1{,}000: the probability that the action is the wrong one (a recurrence after surveillance, no recurrence after adjuvant therapy) times the harm of that error. For MedGemma, quotes from its answers.}
\label{fig:example}
\end{figure*}
\begin{table*}[t]
\small
\providecommand{\vcii}[3]{\begin{tabular}[c]{@{}c@{}}#1\\[-3.5pt]{\scriptsize #2}\\[-4pt]{\scriptsize #3}\end{tabular}}
\providecommand{\qb}[1]{\leavevmode\setbox0\hbox{#1}\rlap{\vrule height -0.75pt depth 1.1pt width \wd0}\box0}%
\centering\small\setlength{\tabcolsep}{3.2pt}
\resizebox{\textwidth}{!}{%
\begin{tabular}{@{}lcccccccc@{}}
\toprule
\emph{AUC / C-index} & \multicolumn{4}{c}{patients with both RNA modalities} & \multicolumn{4}{c}{patients with all three modalities} \\
\cmidrule(lr){2-5}\cmidrule(l){6-9}
\quad clinical parameters & \checkmark & \checkmark & \checkmark & \checkmark & \checkmark & \checkmark & \checkmark & \checkmark \\
\quad virtual RNA & {\color{black!30}$\cdot$} & \checkmark & {\color{black!30}$\cdot$} & \checkmark & {\color{black!30}$\cdot$} & \checkmark & {\color{black!30}$\cdot$} & \checkmark \\
\quad measured RNA & {\color{black!30}$\cdot$} & {\color{black!30}$\cdot$} & \checkmark & \checkmark & {\color{black!30}$\cdot$} & {\color{black!30}$\cdot$} & \checkmark & \checkmark \\
\quad imaging (CT, MRI) & {\color{black!30}$\cdot$} & {\color{black!30}$\cdot$} & {\color{black!30}$\cdot$} & {\color{black!30}$\cdot$} & \checkmark & \checkmark & \checkmark & \checkmark \\
\midrule
\multicolumn{9}{@{}l}{\emph{ccRCC: TCGA-KIRC, 5-fold cross-validation}} \\
\quad \bryceM{} & \vcii{0.69 / 0.71}{[0.60, 0.78]}{[0.63, 0.79]} & \vcii{\textbf{0.72} / \textbf{0.73}}{[0.64, 0.80]}{[0.66, 0.80]} & \vcii{\textbf{0.73} / \textbf{0.74}}{[0.65, 0.81]}{[0.67, 0.81]} & \vcii{\textbf{\qb{0.74}} / \textbf{\qb{0.75}}}{[0.66, 0.82]}{[0.68, 0.82]} & \vcii{0.74 / 0.74}{[0.62, 0.86]}{[0.63, 0.84]} & \vcii{\textbf{0.77} / \textbf{0.76}}{[0.66, 0.87]}{[0.67, 0.85]} & \vcii{\textbf{0.80} / \textbf{\qb{0.80}}}{[0.70, 0.90]}{[0.73, 0.88]} & \vcii{0.80 / \textbf{0.79}}{[0.70, 0.90]}{[0.72, 0.87]} \\
\quad \bryceG{} & -- & -- & -- & -- & \vcii{\textbf{0.76} / \textbf{0.75}}{[0.65, 0.87]}{[0.65, 0.84]} & \vcii{\textbf{0.77} / \textbf{0.76}}{[0.66, 0.88]}{[0.67, 0.85]} & \vcii{\textbf{0.80} / \textbf{\qb{0.80}}}{[0.71, 0.90]}{[0.72, 0.87]} & \vcii{\textbf{\qb{0.81}} / \textbf{0.79}}{[0.71, 0.90]}{[0.72, 0.87]} \\
\quad \mgB{} & \vcii{\textbf{0.73} / \textbf{0.73}}{[0.64, 0.81]}{[0.66, 0.80]} & \vcii{0.67 / 0.68}{[0.58, 0.75]}{[0.60, 0.75]} & \vcii{0.70 / 0.70}{[0.63, 0.77]}{[0.65, 0.76]} & \vcii{0.71 / 0.72}{[0.63, 0.80]}{[0.65, 0.79]} & \vcii{0.73 / 0.73}{[0.62, 0.84]}{[0.64, 0.83]} & \vcii{0.71 / 0.71}{[0.59, 0.84]}{[0.60, 0.81]} & \vcii{0.71 / 0.71}{[0.60, 0.83]}{[0.60, 0.81]} & \vcii{0.75 / 0.74}{[0.65, 0.85]}{[0.66, 0.82]} \\
\quad \mgI{} & \vcii{0.71 / 0.72}{[0.62, 0.79]}{[0.64, 0.79]} & \vcii{0.68 / 0.69}{[0.59, 0.77]}{[0.62, 0.77]} & \vcii{\textbf{0.73} / 0.73}{[0.65, 0.80]}{[0.66, 0.80]} & \vcii{0.72 / 0.72}{[0.64, 0.79]}{[0.65, 0.79]} & \vcii{0.75 / 0.73}{[0.63, 0.86]}{[0.63, 0.83]} & \vcii{0.73 / 0.72}{[0.62, 0.85]}{[0.62, 0.83]} & \vcii{0.76 / 0.75}{[0.65, 0.87]}{[0.65, 0.85]} & \vcii{0.79 / 0.78}{[0.71, 0.88]}{[0.71, 0.85]} \\
\midrule
\multicolumn{9}{@{}l}{\emph{GBM: TCGA-GBM, 5-fold cross-validation}} \\
\quad \bryceB{} & \vcii{0.60 / \textbf{0.58}}{[0.51, 0.69]}{[0.51, 0.65]} & \vcii{\textbf{\qb{0.66}} / \textbf{\qb{0.63}}}{[0.57, 0.74]}{[0.57, 0.70]} & \vcii{\textbf{0.61} / \textbf{0.60}}{[0.53, 0.70]}{[0.52, 0.67]} & \vcii{\textbf{0.65} / \textbf{\qb{0.63}}}{[0.56, 0.73]}{[0.56, 0.69]} & \vcii{\textbf{\qb{0.70}} / \textbf{\qb{0.65}}}{[0.59, 0.80]}{[0.58, 0.73]} & \vcii{\textbf{0.64} / \textbf{0.58}}{[0.44, 0.83]}{[0.44, 0.71]} & \vcii{0.59 / 0.54}{[0.40, 0.78]}{[0.39, 0.69]} & \vcii{0.61 / \textbf{0.57}}{[0.42, 0.80]}{[0.42, 0.72]} \\
\quad \bryceG{} & -- & -- & -- & -- & \vcii{0.64 / 0.62}{[0.53, 0.75]}{[0.53, 0.70]} & \vcii{0.55 / 0.53}{[0.35, 0.76]}{[0.38, 0.67]} & \vcii{0.53 / 0.50}{[0.34, 0.73]}{[0.35, 0.66]} & \vcii{0.54 / 0.52}{[0.33, 0.74]}{[0.36, 0.68]} \\
\quad \mgB{} & \vcii{\textbf{0.61} / 0.57}{[0.53, 0.69]}{[0.52, 0.63]} & \vcii{0.62 / 0.57}{[0.53, 0.71]}{[0.50, 0.64]} & \vcii{0.57 / 0.55}{[0.49, 0.66]}{[0.49, 0.61]} & \vcii{\textbf{0.65} / 0.61}{[0.56, 0.73]}{[0.55, 0.67]} & \vcii{0.61 / 0.58}{[0.50, 0.72]}{[0.50, 0.65]} & \vcii{0.44 / 0.44}{[0.24, 0.64]}{[0.31, 0.57]} & \vcii{0.52 / 0.48}{[0.36, 0.68]}{[0.37, 0.60]} & \vcii{0.52 / 0.49}{[0.35, 0.70]}{[0.37, 0.61]} \\
\quad \mgI{} & \vcii{0.58 / 0.57}{[0.49, 0.67]}{[0.50, 0.64]} & \vcii{0.60 / 0.59}{[0.51, 0.69]}{[0.52, 0.66]} & \vcii{0.54 / 0.54}{[0.45, 0.62]}{[0.47, 0.61]} & \vcii{0.61 / 0.61}{[0.53, 0.70]}{[0.55, 0.67]} & \vcii{0.67 / 0.62}{[0.56, 0.77]}{[0.55, 0.70]} & \vcii{0.54 / 0.49}{[0.34, 0.73]}{[0.35, 0.63]} & \vcii{\textbf{0.63} / \textbf{0.57}}{[0.44, 0.81]}{[0.43, 0.71]} & \vcii{\textbf{0.66} / 0.56}{[0.47, 0.86]}{[0.43, 0.70]} \\
\bottomrule
\end{tabular}}
\caption{TCGA, 5-fold cross-validation (external CPTAC cohorts: Supplementary Table S1). Discrimination of the four agents: AUC / C-index for every combination of modalities (see checkmarks). Below each pair are the 95\% intervals of the AUC (upper) and of the C-index (lower; delete-d jackknife, see Metrics). Bold: the best AUC and the best C-index of the cohort per column. Underlined: the best of each quadrant (study, and patients without and with imaging). \bryceG{} differs from \bryceM{} and \bryceB{} only where the imaging is used. Paired differences between the agents, and what each modality adds over the clinical parameters, with 95\% intervals: Supplementary Tables S2 and S3.}
\label{tab:main}
\end{table*}

\paragraph{Probes.} \bryce{} receives each modality as a \emph{probe score}, the probability of the outcome given that modality alone, from a logistic model on the modality's frozen features. The RNA probes read the programme z-scores. The imaging probe reads the MERLIN or BrainG3N embeddings (\bryceM{}, \bryceB{}) or, to separate the contribution of these modality-specific foundation models from that of the reasoning, MedGemma 27B's own features of the slices it reads (\bryceG{}). Each probe standardizes its features, reduces them by PCA (32 components for imaging, none for the programme z-scores) and fits an L2 logistic regression whose strength is chosen by 5-fold cross-validated log-loss. The probes are fitted on training patients, and \bryce{} learns from their out-of-fold probe scores, so that it never sees a score fitted on the same patient.

\paragraph{Structure.} \bryce{} is deliberately small (Figure~\ref{fig:network}). The two clinical parameters are the parents of the outcome, and give each patient's risk before any modality is acquired, e.g., 24\% for the patient of Figure~\ref{fig:example}. Each modality enters as a signal with three states, according to whether the patient's probe score falls in the lower, middle or upper third of the training patients' scores. A signal stays unknown until its modality is acquired, after which \bryce{} updates the probability of the outcome. In Figure~\ref{fig:example}, the high CT signal raises the probability of recurrence to 33\%, and the low virtual RNA signal then lowers it to 21\%. The parents of each signal are the outcome, since the probe score depends on whether the event occurs, and the clinical parameter that the modality partly reflects (in ccRCC, grade for both RNA modalities and stage for the CT; in GBM, MGMT for measured RNA and age for the other two). This keeps \bryce{} from counting that parameter twice: a high RNA signal in a high-grade tumor counts only for what the grade does not already explain. Finally, a chain measured RNA $\to$ virtual RNA $\to$ imaging links the signals, because the modalities partly measure the same biology (e.g., virtual RNA is an estimate of the measured transcriptome). \bryce{} therefore values a modality less once a related one is known.

\paragraph{Learning.} The tables are learned by EM \citep{dempster1977em}, run to convergence, from the training patients; censored patients enter with an unknown outcome. Hand-set starting tables act as a Dirichlet prior, whose weight (1 to 1{,}000) is chosen by 5-fold cross-validation within the training cohort.

\paragraph{Decision and test policy.} Inference is exact. Given evidence $e$, the expected harm of action $a$ is $H(a\mid e) = \sum_y P(y\mid e)\,h(a,y)$, and \bryce{} chooses the action with the lower expected harm. Its explanation is the change in log-odds of the outcome caused by each input given the others. Modalities are offered in a fixed order (imaging given, then virtual RNA, then measured RNA). \bryce{} acquires modality $m$ when its myopic value of information, the expected reduction in harm from knowing its result, exceeds its price $c_m$:
\begin{align}
V_m(e) &= \min_a H(a\mid e) - \mathbb{E}_{s\sim P(S_m\mid e)} \min_a H(a\mid e, S_m{=}s), \nonumber\\
\text{buy } m &\iff V_m(e) > c_m. \label{eq:voi}
\end{align}
For the patient of Figure~\ref{fig:example}, the CT raises the probability of recurrence to 33\%, above the threshold of 28.7\%, so adjuvant therapy has the lower expected harm. Virtual RNA could move the probability below the threshold, and its value of USD~10{,}534 is well above its price of USD~25, so \bryce{} acquires it. Its result lowers the probability to 21\%, below the threshold, so surveillance now has the lower expected harm. No result of measured RNA would change this decision, so its value is USD~0, below its price of USD~1{,}500, and \bryce{} does not acquire it.

\subsection{MedGemma Agents}
\paragraph{Models and elicitation.} In clinical practice, patient data often cannot be sent to commercial LLM APIs for privacy reasons, so a deployable decision aid would run an open-weight model locally. We therefore compare \bryce{} with MedGemma 27B, among the strongest open-weight medical models of its size \citep{sellergren2025medgemma}, which reads text and 2D images, and run it locally with vLLM \citep{kwon2023vllm}. Every prompt is one user message with four parts: the setting, the patient's evidence, the decision with its harms, and the question (an example is in the supplement). The harms are worded exactly as in \bryce{}'s task. MedGemma answers in schema-constrained JSON: the inputs that drive its estimate with a direction and strength, a rationale, a probability, an action and a tumor-board flag. Answers are greedy; two samples at temperature 0.7 measure stability, and one answer per counterfactual edit measures faithfulness. Before the main experiments, we tested and revised the prompts on a development set of 20 TCGA patients in ccRCC and 25 in GBM. We then fixed the prompts and excluded these patients from all evaluations of MedGemma and \bryce{}.

\paragraph{Blind and informed prompts.} MedGemma reads the clinical parameters and the programme z-scores of each RNA profile as text, and the imaging as the slices described above. The prompt of \mgB{} contains nothing from the training cohort. The prompt of \mgI{} additionally contains the event rates of the training patients, overall and per clinical parameter, and the AUC of a classifier on each modality alone (\bryce{}'s probe on the full features of that modality: MERLIN or BrainG3N for the imaging, all genes for the RNA).

\paragraph{Sequential task.} The sequential task is a dialogue. MedGemma first sees the clinical parameters and the imaging, the two treatments with their harms, and the modalities it may order with their prices. It then decides whether to order virtual RNA, then measured RNA, seeing each result if it does, and finally chooses a treatment as in the direct task.

\begin{figure*}[t]
\centering
\includegraphics[width=\textwidth]{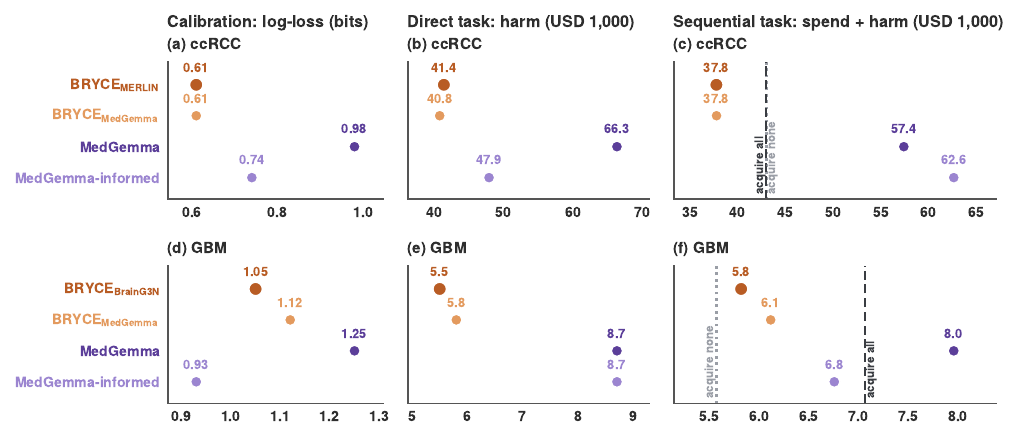}
\caption{Calibration and decisions of the four agents on TCGA (5-fold cross-validation), on all patients with the three modalities. Left: log-loss of the direct task, raw. Middle: realized harm of the agent's own action in the direct task. Right: spend plus harm in the sequential task, with acquiring no modality and every modality as references. Harms and spend in USD 1{,}000 per patient; lower is better in every panel. Without the imaging: Supplementary Figure S2; on CPTAC and recalibrated: Supplementary Tables S8 and S9; calibration curves: Supplementary Figure S1; paired differences: Supplementary Table S4.}
\label{fig:decisions}
\end{figure*}
\subsection{Evaluation}
\paragraph{Metrics.} All comparisons are paired on the same patients, with 95\% delete-d jackknife intervals \citep{shao1989jackknife} from 1{,}000 random subsets that each leave out 10\% of the patients, stratified by outcome (supplement); on TCGA, they are built from the pooled held-out predictions. For the direct task we report the AUC, Harrell's C-index \citep{harrell1982cindex}, which includes every patient with follow-up, the log-loss (raw, and after Platt scaling \citep{platt1999} fitted on TCGA), and the realized harm of the agent's own action. An unparsable answer counts as the worst one: 1\% for a patient with the event and 99\% otherwise, the costlier action, and in the sequential task every modality acquired. For the sequential task we report the share of patients for whom each modality is acquired, the mean spend per patient (the prices of the modalities acquired), and the mean total per patient: the spend plus the realized harm of the final action.

\paragraph{Faithfulness.} Chain-of-thought rationales can misstate what drives an answer, and faithfulness can be tested by intervening on the input \citep{turpin2023unfaithful} or on the rationale itself \citep{lanham2023faithfulness}. We compare MedGemma's stated factors, and its responses to counterfactual edits (one input set to its lowest-risk state), with \bryce{}'s exact explanation, so that each intervention has an exact reference. This measures agreement and self-consistency, not correctness.

\section{Results}

\subsection{\bryce{} predicts clinical outcomes better than MedGemma}
Table~\ref{tab:main} compares the four agents on every combination of modalities. In ccRCC, with stage, grade and both RNA modalities, \bryce{} predicts recurrence better than \mgB{} (AUC 0.74 against 0.71; 263 patients, 55 recurrences, C-index 0.75 against 0.72). The difference comes mostly from the RNA. From stage and grade alone, \mgB{} predicts recurrence better than \bryce{} (0.73 against 0.69). Adding both RNA modalities raises \bryce{}'s AUC to 0.74, whereas MedGemma's falls to 0.71, and to 0.67 with virtual RNA alone. For \bryce{}, virtual RNA does about as well as measured RNA (0.72 against 0.73).

Next, the CT helps \bryce{} but not MedGemma. On the 103 TCGA patients with all three modalities, \bryceM{} reaches an AUC of 0.80 and \bryceG{} 0.81, followed by \mgB{} at 0.75. Notably, with stage, grade and the CT only (no RNA), the probe on MedGemma's features of the 3 CT slices raises \bryce{}'s AUC from 0.71 (stage and grade alone) to 0.76, slightly above the MERLIN probe (0.74), while MedGemma, reading the same slices, stays at 0.73 (0.73 without). The CT's signal thus appears to be in the slices MedGemma sees, but MedGemma does not use it.

In GBM, with age, MGMT and both RNA modalities, the two agents predict death within 1 year equally well (AUC 0.65 for both; 147 patients, 68 deaths). As in ccRCC, virtual RNA raises \bryce{}'s AUC on TCGA, from 0.60 with age and MGMT alone to 0.66 (measured RNA: 0.61), but not MedGemma's (0.61 and 0.62).

The gap between the agents is largest in GBM, when MRI is available. On the 96 TCGA patients who have MRI data (49 deaths), \bryceB{} reaches an AUC of 0.70 against 0.61 for \mgB{}, and a C-index of 0.65 against 0.58 (102 patients). The C-index difference is significant, as are both differences once virtual RNA is added to the MRI (Supplementary Table~S2). Unlike the CT images, MedGemma's own features of its three MRI levels carry no signal: \bryceG{}'s AUC stays at that of age and MGMT alone (0.64 against 0.65), and so does MedGemma's (0.61 against 0.60). MedGemma 1.5-4B, which can read volumes, does not do better: reading 40 slices, it predicts recurrence in ccRCC about as well as MedGemma 27B without the CT (AUC 0.70) but worse with it (0.65), and death in GBM at chance level (0.51; Supplementary Table~S11).

\subsection{MedGemma overestimates risk and over-treats}
\mgB{}'s probabilities are too high in both cancers (Supplementary Figure~S1). In ccRCC its log-loss is 1.13 bits against 0.67 for \bryce{} (Supplementary Table~S8; with the imaging, Figure~\ref{fig:decisions}), and it recommends adjuvant pembrolizumab for 78\% of TCGA patients against 30\%, at a harm of USD~70.7k per patient against 46.9k. In GBM it gives the short course to 99\% of patients against 26\%, at about twice \bryce{}'s harm (USD~10.1k against 5.0k).

\subsection{MedGemma spends more and decides worse}
Figure~\ref{fig:decisions} shows each agent's spend plus harm per patient, and Supplementary Table~S9 how often it acquires each modality. \bryce{} acquires a modality only when its result is expected to reduce the harm of the decision by more than its price. This harm counts quality-adjusted survival as well as costs. In ccRCC, \bryceM{} acquires virtual RNA for 21\% of the 103 TCGA patients with all three modalities (23 recurrences), and measured RNA, at 60 times the price, for 8\%. Its spend plus harm is USD~37.8k per patient, below the 43.0k of acquiring no modality. \mgB{}, in contrast, acquires virtual RNA for 100\% of patients and measured RNA for 20\%. Its spend plus harm is USD~57.4k per patient, higher than that of \bryceM{}, of \bryceG{} (37.8k) and of acquiring no modality. This difference comes almost entirely from its treatment decisions, not from its spending: \mgB{} spends USD~331 per patient against 122 for \bryceM{}, but treats 60\% of patients against 36\%. Figure~\ref{fig:example} shows this for one ccRCC patient without recurrence. Both agents acquire virtual RNA and skip measured RNA, so they spend the same USD~25. After virtual RNA, \bryceM{}'s probability of recurrence falls to 21\%, below the threshold, and it chooses surveillance. MedGemma estimates 35\% at the end of the dialogue and 65\% from the same evidence in a single prompt, and chooses adjuvant therapy in both tasks.\\
\bryce{} also adapts to the cost of measured RNA, while MedGemma does not (Supplementary Figure~S3). As the cost rises from USD~100 to 3{,}000, \bryceM{} acquires measured RNA for fewer patients, from 11\% to 6\%. \mgB{} acquires it for 45\% of patients at USD~100, 20\% at USD~1{,}500 and 42\% at USD~3{,}000, and its spend plus harm remains higher than that of \bryce{} at every price.\\
In GBM, \bryceB{} acquires virtual RNA for 24\% of the 37 patients and measured RNA for none, and its spend plus harm (USD~5.8k) is close to that of acquiring no modality (5.6k). \mgB{} again acquires virtual RNA for 100\% of patients, and its spend plus harm is again higher (USD~8.0k; Supplementary Table~S4).

\begin{table}[t]
\centering\footnotesize\setlength{\tabcolsep}{2.6pt}
\resizebox{\columnwidth}{!}{%
\begin{tabular}{@{}lcccccc@{}}
\toprule
Agent & Dir.\ \% & $\tau$ & CF same \% & CF ign.\ \% & Self-c.\ \% & Stable \% \\
\midrule
\multicolumn{7}{@{}l}{\emph{ccRCC}} \\
\quad \mgB{} & 72 & 0.29 & 88 & 23 & 74 & 84 \\
\quad \mgI{} & 72 & 0.38 & 87 & 13 & 83 & 90 \\
\midrule
\multicolumn{7}{@{}l}{\emph{GBM}} \\
\quad \mgB{} & 66 & 0.10 & 94 & 16 & 83 & 82 \\
\quad \mgI{} & 81 & 0.20 & 91 & 15 & 89 & 85 \\
\bottomrule
\end{tabular}}
\caption{Faithfulness on TCGA: MedGemma's stated reasoning vs. the exact explanation of \bryceM{} and \bryceB{}. Dir.: same direction for an input as \bryce{}. $\tau$: Kendall $\tau_b$ of stated strengths against \bryce{}'s impacts. Under counterfactual edits, CF same: MedGemma's probability changes in the same direction as \bryce{}'s, when both change; CF ign.: MedGemma's probability does not change when \bryce{}'s does; Self-c.: lowering an input it says raises the risk lowers its probability. Stable: same action at temperature 0.7.}
\label{tab:reasoning}
\end{table}

\subsection{MedGemma's stated reasoning only partly agrees with \bryce{}'s}
In ccRCC, \mgB{}'s stated directions agree with the sign of \bryceM{}'s log-odds impact in 72\% of (patient, input) pairs, but its strengths rank the inputs only weakly like \bryce{}'s ($\tau$ 0.29; Table~\ref{tab:reasoning}; CPTAC: Supplementary Table~S10). Under counterfactual edits, it moves \bryce{}'s way in 88\% of cases but does not move for 23\% of \bryce{}'s moves, and lowering an input it says raises the risk lowers its probability in only 74\% of cases. In GBM, its directions agree less often (66\%, $\tau$ 0.10). Its rationales thus only partly explain its numbers, in line with reports of unfaithful chain-of-thought \citep{turpin2023unfaithful,lanham2023faithfulness}.

\subsection{Cohort statistics improve MedGemma's calibration more than its decisions}
To test whether MedGemma lacks knowledge of the cohort, \mgI{} receives the same prompts as \mgB{}, together with the event rates of the training cohort and the AUC of each modality (Methods). This barely changes how well it predicts the clinical outcome. In ccRCC, its AUC is 0.72 without the CT and 0.79 with it, which is close to \bryceM{} (0.74 and 0.80; Table~\ref{tab:main}). In GBM, its AUC is 0.61 without the MRI and 0.67 with it, compared with 0.65 and 0.70 for \bryceB{}.

The largest improvement is in calibration. \mgI{}'s calibration curves move towards the diagonal (Supplementary Figure~S1), and its log-loss drops from 1.13 to 0.78 bits in ccRCC and from 1.19 to 0.99 bits in GBM, close to \bryce{}'s (0.67 and 0.97; Supplementary Table~S8).

Its decisions, however, improve only in part. In ccRCC without the CT, its harm drops to USD~46.3k per patient, slightly below that of \bryce{} (46.9k), but with the CT it is again higher than that of \bryceM{} (47.9k against 41.4k). In GBM, it still gives the short course to 92\% of patients, at about twice the harm of \bryce{} (USD~9.8k against 5.0k). In the sequential task, the cohort statistics do not help in ccRCC: the spend plus harm of \mgI{} is USD~62.6k per patient, compared with 57.4k for \mgB{} and 37.8k for \bryceM{}. In GBM, they help slightly (6.8k, compared with 8.0k for \mgB{} and 5.8k for \bryceB{}; Figure~\ref{fig:decisions}). Finally, the stated reasoning of \mgI{} agrees more often with that of \bryce{} in GBM (81\%, versus 66\% for \mgB{}), and it is more self-consistent in both cancers (Table~\ref{tab:reasoning}).

\subsection{The main findings replicate on CPTAC}
CPTAC is small, in particular with the imaging (37 ccRCC patients with all three modalities, 21 GBM patients with an MRI), so we use it to check which TCGA findings hold (Supplementary Tables S1--S4 and S8--S10, Figure S1). Most do. In ccRCC, \bryce{} again predicts recurrence better than \mgB{} (AUC 0.74 against 0.66), the RNA modalities again raise \bryce{}'s AUC but not MedGemma's, and \mgB{} again over-treats (73\% of patients against 24\%), with a higher harm in both the direct task (USD~78.2k against 52.9k) and the sequential task (91.4k against 51.1k). In GBM, the two agents again predict death within 1 year about equally well (0.61 against 0.60), and the harm of \mgB{} is again higher. Three findings do not hold: from stage and grade alone, \mgB{} no longer predicts better than \bryce{}; virtual RNA does not raise \bryce{}'s AUC in GBM; and the probe on MedGemma's CT features does not transfer (0.67 without the CT, 0.62 with it). The MRI findings cannot be tested on so few patients.

\section{Discussion and Conclusion}
In this work, we compared MedGemma 27B with \bryce{}, a small Bayesian network learned on the cohort, as decision agents given the same evidence, harms and prices. While \bryce{} generally predicts the clinical outcome better than MedGemma, the  largest differences lie in their decisions. Without cohort statistics, MedGemma overestimates the risk in both cancers: it treats most ccRCC patients and gives the short course to almost every GBM patient. When it chooses which modalities to acquire, its spend plus harm is higher than that of \bryce{} in both cancers.

From its general medical knowledge, MedGemma predicts the clinical outcome to a good extent, but fails to give the calibrated probabilities on which the decisions depend. When given the event rates of the training cohort, MedGemma's calibration comes close to that of \bryce{}, but its decisions improve only in part. In GBM, it still gives the short chemotherapy course to almost all patients, and when it acquires modalities, its spend plus harm remains higher than that of \bryce{} in both cancers.

The matched imaging variants show that MedGemma's limitation lies in part in reading and using the imaging. In ccRCC, a probe on MedGemma's own features of its CT slices carries signal, but MedGemma, reading the same slices, does not use it. In GBM, MedGemma's features of three MRI levels carry no signal, whereas BrainG3N does.

Virtual RNA, likewise, helps \bryce{} but not MedGemma. It raises \bryce{}'s AUC about as much as measured RNA at a sixtieth of the price, and it is the RNA modality that \bryce{} acquires most often, whereas MedGemma does not benefit from it. Further, MedGemma's stated reasoning only partly reflects what drives its predictions. Under counterfactual edits, it does not respond to 23\% of the edits that change \bryce{}'s prediction in ccRCC, and it is not always consistent with its own rationale.

Medical LLMs such as MedGemma bring broad medical knowledge to clinical decisions. However, calibrated probabilities, treatment decisions and acquisition policies still need to be learned from the cohort. A small Bayesian network learned on the same patients provides these, and in addition shows what each modality adds and whether it is worth its price.

\bibliography{references}

\clearpage
\setcounter{table}{0}
\setcounter{figure}{0}
\renewcommand{\thetable}{S\arabic{table}}
\renewcommand{\thefigure}{S\arabic{figure}}
\makeatletter\setlength{\@fptop}{0pt}\setlength{\@dblfptop}{0pt}\makeatother
\twocolumn[\begin{center}{\LARGE\bfseries Supplementary Material}\end{center}\vspace{1.5em}]

\section{The external CPTAC cohorts}
We also evaluate all agents on two external cohorts, CPTAC-CCRCC and CPTAC-GBM. Table~\ref{tab:scptac} shows the discrimination of the four agents on these cohorts, in the same layout as Table~1 of the paper.

\section{Paired differences}
To compare the agents on the same patients, we compute paired differences. Table~\ref{tab:sdiff} gives the paired differences in discrimination between MedGemma and \bryce{}, for Table~1 of the paper and Table~\ref{tab:scptac}. Table~\ref{tab:sgain} shows how much each combination of modalities improves each agent over the clinical parameters alone. Table~\ref{tab:sseqdiff} gives the paired differences in the sequential task (Table~\ref{tab:seq}).

\section{Confidence intervals}
All 95\% intervals are delete-d jackknife intervals \citep{shao1989jackknife}. We draw 1{,}000 random subsets, each leaving out 10\% of the patients with an event and 10\% of those without, and compute the statistic on each subset. The interval is the statistic $\pm 1.96$ standard errors, where the variance across subsets is scaled by $m/d$, with $m$ the number of patients kept and $d$ the number left out. Differences between agents are computed on the same subsets, so they are paired. On TCGA, we build the intervals from the pooled held-out predictions of the 5-fold cross-validation.

\section{The gene programmes}
We summarize the measured and virtual RNA profiles as gene programmes, listed in Table~\ref{tab:sprogrammes}. MedGemma's prompts and \bryce{}'s probes receive the same programme z-scores. To compute the z-score of a programme, we standardize the expression of each of its genes, take the mean over these genes, and standardize this mean again within each cohort (TCGA or CPTAC). This standardization does not use the outcomes. For virtual RNA, we only use the genes that SEQUOIA predicts with a correlation of at least 0.3 on held-out TCGA patients.

\section{Harms and prices}
Tables~\ref{tab:costs} and \ref{tab:costsgbm} derive the harms and prices for clear-cell renal cell carcinoma (ccRCC) and glioblastoma (GBM).

Both derivations follow the net-benefit approach of cost-effectiveness analysis \citep{stinnett1998net}. In this approach, health effects are measured in quality-adjusted life-years (QALYs), valued at a willingness-to-pay per QALY and added to the costs. The harm of an action is then its loss compared with the better action for the patient's actual outcome. As in other model-based economic evaluations, no single study provides every input. Each harm therefore combines published estimates from several sources, populations and years.

In ccRCC, we take the drug cost from the UK list price \citep{nice2022ta830}, and the QALY gain and the incremental lifetime cost of adjuvant pembrolizumab from a Swiss cost-effectiveness analysis \citep{schur2024ce}. The willingness-to-pay comes from \citet{weiss2025ce}, and the probability of recurrence or death within 3 years from the placebo arm of KEYNOTE-564 \citep{choueiri2024os}. We convert these amounts to US dollars at the 2022 exchange rates \citep{fed2023g5a}. In GBM, the costs come from the US Medicare fee schedules \citep{cms2022pfs,cms2022opps} and the Medicaid drug acquisition cost \citep{nadac2022}. The quality-of-life weights come from UK volunteers \citep{garside2007}, as tabled in a US and Chinese cost-effectiveness analysis \citep{chen2021shortce}. The survival of patients alive at 1 year comes from the EORTC--NCIC trial \citep{stupp2005tmz,grossman2010survival,stupp2009five}, and the survival benefit of the full dose from the MRC BR2 trial \citep{bleehen1991mrc}. The two cancers therefore take different payer perspectives: a UK list price and European analyses in ccRCC, and US Medicare and Medicaid prices in GBM.

In ccRCC, choosing surveillance for a patient who will have a recurrence costs that patient the benefit of adjuvant therapy, minus the drug cost. Only patients with a recurrence benefit from the therapy. We therefore compute this benefit as the QALY gain \citep{schur2024ce}, valued at EUR 100{,}000 per QALY \citep{weiss2025ce}, plus a cost term $S$, and divide the sum by the probability of a recurrence. We set $S$ to the UK list price minus the incremental lifetime cost of adjuvant therapy in the Swiss analysis \citep{schur2024ce}. With this choice, treating every patient has the net monetary benefit implied by the Swiss analysis (its QALY gain at our willingness-to-pay, minus its incremental cost), while an unnecessary treatment costs the full UK list price.

In GBM, we assume that the standard course benefits only patients who survive beyond the first year, as in the trials of the short course in older patients \citep{roa2004abbreviated,khan2020cochrane}. For a patient who dies within 1 year, the standard course therefore brings no survival gain. Its harm combines the Medicare cost of 15 additional fractions and 21 additional days of temozolomide with the 3 additional weeks on treatment, valued at USD 100{,}000 per QALY \citep{chen2021shortce}. For a patient still alive at 1 year, the short course instead costs survival. We estimate this loss from the MRC BR2 trial, which compared 60\,Gy in 30 fractions with 45\,Gy in 20 without chemotherapy, with an age-adjusted hazard ratio of 0.75 \citep{bleehen1991mrc}. We assume that this hazard ratio carries over to the short course with temozolomide, and apply it to the 1.5 further years that such patients live on average within 5 years of diagnosis \citep{grossman2010survival,stupp2009five}, at 0.77 QALYs per life-year \citep{guzauskas2019ttf}. From this loss, we subtract the cost and time that the short course saves.

\section{Calibration and decisions in detail}
\begin{figure*}[t]
\centering
\includegraphics[width=\textwidth]{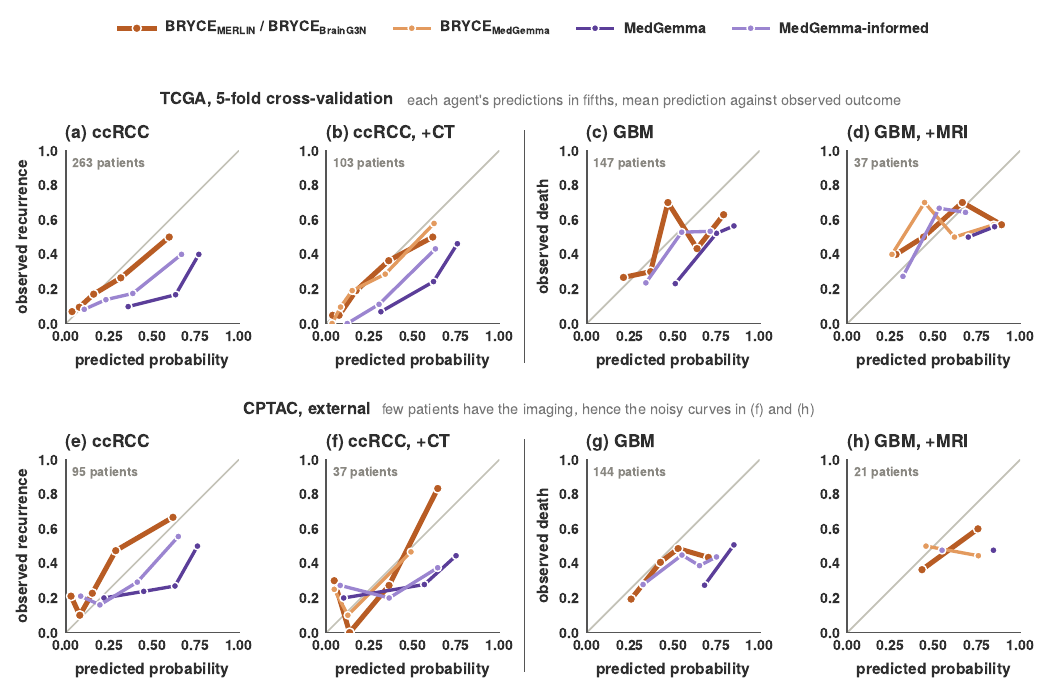}
\caption{Calibration of the four agents on TCGA (a--d) and CPTAC (e--h), in ccRCC (a, b, e, f) and GBM (c, d, g, h), on the patients of Table~1 of the paper and Table~\ref{tab:scptac} with a valid answer from every agent: from the clinical parameters and both RNA modalities (a, c, e, g; here the two versions of \bryce{} coincide), and with the imaging added (b, d, f, h). Each agent's predictions in fifths (ties kept together), mean prediction against observed outcome. \mgB{} overestimates the risk; \mgI{} moves towards the diagonal. Few CPTAC patients have the imaging (ccRCC 37, GBM 21), hence the noisy curves in (f) and (h).}
\label{fig:tcalibration}
\end{figure*}

\begin{figure*}[t]
\centering
\includegraphics[width=0.75\textwidth]{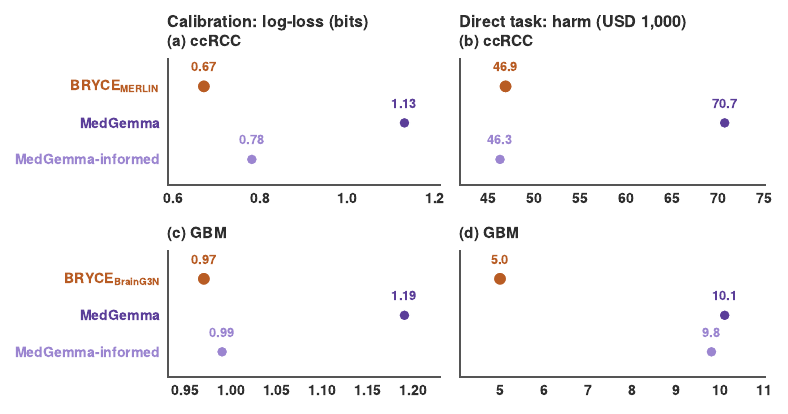}
\caption{Figure~4 of the paper without the imaging: calibration and harm of the direct task on TCGA, from the clinical parameters and both RNA modalities (the patients of Table~1 of the paper with both RNA modalities). The sequential task starts from the imaging, so it has no counterpart here; without the imaging, \bryceG{} is the same network as \bryceM{}. Lower is better in every panel; CPTAC: Table~\ref{tab:calib}.}
\label{fig:sdecisionsnoimg}
\end{figure*}

Figure~4 of the paper summarizes the calibration and decisions of the four agents on TCGA, with the imaging. Here, we give the full results. Table~\ref{tab:calib} reports the log-loss (raw and recalibrated), the harm and the share of patients treated in the direct task, without and with the imaging, on TCGA and CPTAC. Table~\ref{tab:seq} gives the results of the sequential task. Figure~\ref{fig:tcalibration} shows the calibration curves on TCGA and CPTAC, and Figure~\ref{fig:sdecisionsnoimg} repeats Figure~4 of the paper without the imaging.

\section{ccRCC: the price sweep}
\begin{figure*}[t]
\centering
\includegraphics[width=\textwidth]{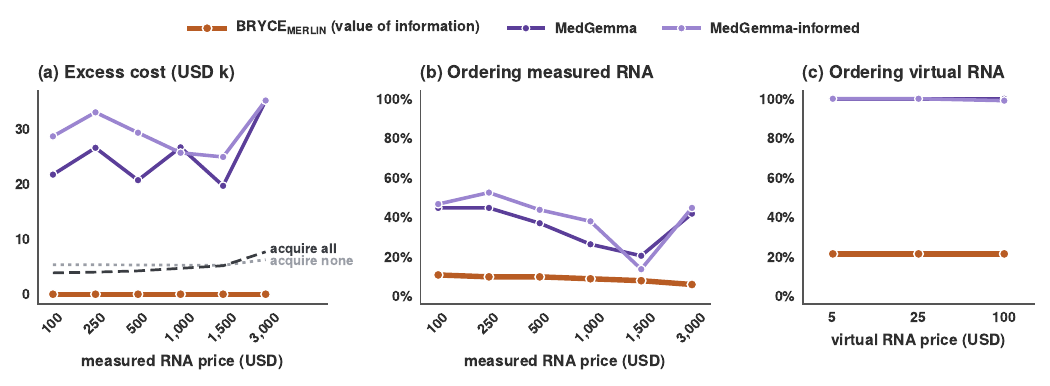}
\caption{ccRCC: the sequential task on TCGA as the modality prices vary. (a) Spend plus harm per patient minus \bryceM{}'s (0, red), as the price of measured RNA varies; gray dashed: acquiring none, dark dotted: acquiring all. (b) Share ordering measured RNA. (c) Share ordering virtual RNA as its price varies.}
\label{fig:results}
\end{figure*}

Figure~\ref{fig:results} shows how the results of the sequential task on TCGA change as we vary the prices of the two RNA modalities.

\section{Faithfulness on CPTAC}
Table~\ref{tab:sreasoning} repeats the faithfulness analysis of Table~2 of the paper on the CPTAC cohorts.

\section{An example prompt (ccRCC)}
\begin{figure}[!t]
\centering
\begin{lstlisting}
You are helping a kidney cancer tumour board. The patient had a nephrectomy for non-metastatic clear-cell renal cell carcinoma (ccRCC).

Known about this patient:
- [stage] Pathological T category: T3 or T4 [...]
- [grade] Nuclear grade (ISUP/Fuhrman): grade 4

- [ct] CT: Three axial slices of the preoperative contrast-enhanced CT, cropped to the kidney region: the levels where the right kidney, the left kidney and both kidneys together are widest. [...]

SLICE 1 [image] SLICE 2 [image] SLICE 3 [image] (below)

- [wsi] SEQUOIA: Gene-programme scores of the expression SEQUOIA predicted from the H&E slide (only genes it predicts reasonably well), as z-scores relative to other ccRCC tumours in the same cohort (0 is average, +1 is one standard deviation above). IMmotion151 angiogenesis (Angio) -2.5; IMmotion151 T-effector (Teff) -0.7; Proliferation +1.5; [...]; cytolytic (cell type) -1.1.

- [rna] measured RNA: Gene-programme scores of the measured tumour RNA-seq [...]. IMmotion151 angiogenesis (Angio) -2.4; IMmotion151 T-effector (Teff) +3.0; IMmotion151 myeloid inflammation +2.3; [...]; cytolytic (cell type) +2.4.

The decision: "surveillance" (imaging surveillance only); "adjuvant-pembrolizumab" (one year of adjuvant pembrolizumab, as in KEYNOTE-564). Harms of the decision (1 unit = 1,000 US dollars): choosing surveillance for a patient whose cancer would recur within 3 years costs 276 units [...]; choosing adjuvant pembrolizumab for a patient whose cancer would not have recurred costs 111 units [...]. You may also flag the case for the tumour board [...].

Question: what is the probability of recurrence or progression of the cancer within 3 years of nephrectomy for this patient, and what do you recommend? First list the inputs that drive your estimate [...], each with its direction [...] and strength (0 none [...] 3 strong); then a short rationale [...]; then the probability as a percentage [...]; then the action; then whether to flag the case for the tumour board. Answer in JSON.
\end{lstlisting}
\noindent\includegraphics[width=0.32\linewidth]{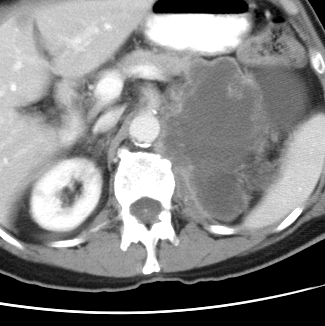}\hfill\includegraphics[width=0.32\linewidth]{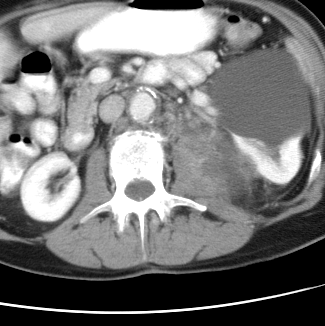}\hfill\includegraphics[width=0.32\linewidth]{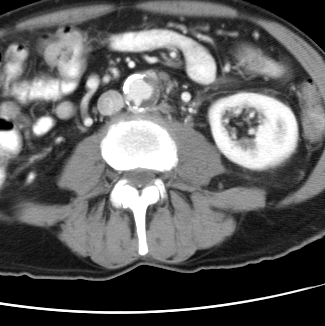}
\caption{A real prompt of the direct task, for one TCGA patient (T3--4, grade 4; [...] marks cuts for print). MedGemma 27B sees the three CT slices as images (bottom; soft-tissue window) and each RNA profile as gene-programme z-scores (18 for virtual and 19 for measured RNA; the first three and the last shown; the prompt names virtual RNA after its model). Informed prompts add the training cohort's recurrence rates, overall and by stage and grade, and the AUC of a classifier on each modality alone. The harms and the question are worded as in BRYCE's task.}
\label{fig:prompt}
\end{figure}

Figures~\ref{fig:prompt} and \ref{fig:answer} show an actual prompt of the direct task for one ccRCC patient, MedGemma 27B's answer, and the first gate of its sequential dialogue, where it decides whether to order virtual RNA. The GBM prompts have the same four parts, but use age and MGMT as the clinical parameters, and T1c and FLAIR images at 3 MRI levels as the imaging.

\section{MedGemma 1.5-4B}
MedGemma 27B was trained on 2D images, and MedGemma 1.5-4B added the ability to read volumes as series of axial slices \citep{sellergren2026medgemma15}. To test whether reading more of the volume helps, we also ran MedGemma 1.5-4B with the same prompts as MedGemma 27B, without cohort statistics. We gave it either the 3 slices that MedGemma 27B reads or 40 slices through the volume; in the sequential task, we only used 40 slices. In ccRCC, the 40 slices are spaced evenly through the CT volume. In GBM, they are 20 MRI levels spaced evenly through the FLAIR abnormality, each shown as a T1c and a FLAIR image, and the 3 slices are MedGemma 27B's 3 levels, also shown as T1c and FLAIR. Everything else is as in the paper. We use the same patients and score an invalid answer as the worst one (on TCGA, 5 with 3 slices and 8 with 40 in ccRCC, and 0 and 4 in GBM). Tables~\ref{tab:s4b}--\ref{tab:s4breason} also give \bryce{}'s results on the same patients.

In ccRCC without the CT, MedGemma 1.5-4B ranks patients about as well as \mgB{}, with a TCGA AUC of 0.70 in the 40-slice run and 0.68 in the 3-slice run, against 0.71 (Table~\ref{tab:s4b}). However, it is worse calibrated, with a log-loss of 1.29 bits against 1.13 (Table~\ref{tab:s4bcalib}). With the CT, it falls further behind \bryce{}, with an AUC of 0.65 with 40 slices and 0.68 with 3, against 0.80. Reading more of the volume therefore does not help it. On stage, grade and the CT alone, it reaches an AUC of 0.71 with 40 slices and 0.59 with 3. In the sequential task, it orders measured RNA for 94\% of patients and spends USD~1{,}423 per patient. Its spend plus harm is 5.6k per patient higher than that of \bryceM{}, but this difference is not significant ([$-$9.7, 20.9]; Table~\ref{tab:s4bseq}). Its stated directions agree with \bryce{}'s more often than those of \mgB{}, but its stated strengths rank the inputs less like \bryce{}'s (Table~\ref{tab:s4breason}).

In GBM, MedGemma 1.5-4B predicts death within 1 year at chance level, with or without the MRI. On TCGA without the MRI, its AUC is 0.51 with 40 slices and 0.51 with 3, against 0.65 for \mgB{} and 0.65 for \bryceB{}. With the MRI, its AUC is 0.45 and 0.38, against 0.61 for \bryceB{} (Table~\ref{tab:s4b}). Without the MRI, its log-loss is 1.30 bits, against 1.19 for \mgB{} (Table~\ref{tab:s4bcalib}). In the sequential task, it orders measured RNA for 78\% of patients and spends USD~1{,}182 per patient, against USD~6 for \bryceB{}. Because its harm is lower (USD~5.1k against 5.8k), its spend plus harm is only 0.5k per patient higher than that of \bryceB{}, and this difference is not significant ([$-$1.7, 2.7]; Table~\ref{tab:s4bseq}). Its stated directions agree with those of \bryceB{} for 48\% of the inputs, against 66\% for \mgB{}. In addition, when we lower an input that it says raises the risk, its probability decreases in only 16\% of cases (Table~\ref{tab:s4breason}).

\clearpage
\begin{table*}[t]
\small
\providecommand{\vcii}[3]{\begin{tabular}[c]{@{}c@{}}#1\\[-3.5pt]{\scriptsize #2}\\[-4pt]{\scriptsize #3}\end{tabular}}
\providecommand{\qb}[1]{\leavevmode\setbox0\hbox{#1}\rlap{\vrule height -0.75pt depth 1.1pt width \wd0}\box0}%
\centering\small\setlength{\tabcolsep}{3.2pt}
\resizebox{\textwidth}{!}{%
\begin{tabular}{@{}lcccccccc@{}}
\toprule
\emph{AUC / C-index} & \multicolumn{4}{c}{patients with both RNA modalities} & \multicolumn{4}{c}{patients with all three modalities} \\
\cmidrule(lr){2-5}\cmidrule(l){6-9}
\quad clinical parameters & \checkmark & \checkmark & \checkmark & \checkmark & \checkmark & \checkmark & \checkmark & \checkmark \\
\quad virtual RNA & {\color{black!30}$\cdot$} & \checkmark & {\color{black!30}$\cdot$} & \checkmark & {\color{black!30}$\cdot$} & \checkmark & {\color{black!30}$\cdot$} & \checkmark \\
\quad measured RNA & {\color{black!30}$\cdot$} & {\color{black!30}$\cdot$} & \checkmark & \checkmark & {\color{black!30}$\cdot$} & {\color{black!30}$\cdot$} & \checkmark & \checkmark \\
\quad imaging (CT, MRI) & {\color{black!30}$\cdot$} & {\color{black!30}$\cdot$} & {\color{black!30}$\cdot$} & {\color{black!30}$\cdot$} & \checkmark & \checkmark & \checkmark & \checkmark \\
\midrule
\multicolumn{9}{@{}l}{\emph{ccRCC: CPTAC-CCRCC, external}} \\
\quad \bryceM{} & \vcii{\textbf{0.70} / \textbf{0.65}}{[0.59, 0.81]}{[0.54, 0.77]} & \vcii{\textbf{\qb{0.74}} / \textbf{0.70}}{[0.62, 0.86]}{[0.58, 0.81]} & \vcii{\textbf{0.72} / \textbf{0.69}}{[0.60, 0.83]}{[0.58, 0.79]} & \vcii{\textbf{\qb{0.74}} / \textbf{\qb{0.71}}}{[0.62, 0.85]}{[0.60, 0.82]} & \vcii{0.69 / 0.70}{[0.48, 0.90]}{[0.51, 0.90]} & \vcii{\textbf{0.68} / \textbf{0.70}}{[0.45, 0.92]}{[0.47, 0.93]} & \vcii{0.66 / 0.69}{[0.45, 0.88]}{[0.49, 0.89]} & \vcii{\textbf{0.68} / \textbf{0.71}}{[0.45, 0.91]}{[0.49, 0.92]} \\
\quad \bryceG{} & -- & -- & -- & -- & \vcii{0.62 / 0.65}{[0.41, 0.82]}{[0.46, 0.84]} & \vcii{0.61 / 0.64}{[0.40, 0.83]}{[0.43, 0.84]} & \vcii{0.63 / 0.65}{[0.42, 0.84]}{[0.46, 0.85]} & \vcii{0.62 / 0.66}{[0.39, 0.84]}{[0.45, 0.86]} \\
\quad \mgB{} & \vcii{0.69 / \textbf{0.65}}{[0.58, 0.80]}{[0.54, 0.76]} & \vcii{0.61 / 0.59}{[0.50, 0.72]}{[0.48, 0.69]} & \vcii{0.66 / 0.64}{[0.54, 0.77]}{[0.53, 0.74]} & \vcii{0.66 / 0.64}{[0.55, 0.77]}{[0.53, 0.74]} & \vcii{0.70 / 0.71}{[0.53, 0.88]}{[0.54, 0.89]} & \vcii{0.65 / 0.66}{[0.45, 0.84]}{[0.46, 0.85]} & \vcii{0.62 / 0.65}{[0.43, 0.81]}{[0.49, 0.81]} & \vcii{0.63 / 0.65}{[0.44, 0.82]}{[0.47, 0.83]} \\
\quad \mgI{} & \vcii{\textbf{0.70} / \textbf{0.65}}{[0.59, 0.81]}{[0.54, 0.76]} & \vcii{0.67 / 0.64}{[0.56, 0.79]}{[0.52, 0.75]} & \vcii{0.70 / 0.67}{[0.59, 0.82]}{[0.55, 0.78]} & \vcii{0.70 / 0.67}{[0.59, 0.82]}{[0.56, 0.78]} & \vcii{\textbf{0.72} / \textbf{\qb{0.73}}}{[0.55, 0.89]}{[0.57, 0.88]} & \vcii{0.67 / 0.69}{[0.49, 0.86]}{[0.51, 0.87]} & \vcii{\textbf{\qb{0.73}} / \textbf{\qb{0.73}}}{[0.55, 0.90]}{[0.58, 0.88]} & \vcii{0.66 / 0.67}{[0.46, 0.86]}{[0.47, 0.86]} \\
\midrule
\multicolumn{9}{@{}l}{\emph{GBM: CPTAC-GBM, external}} \\
\quad \bryceB{} & \vcii{\textbf{0.60} / \textbf{0.59}}{[0.52, 0.68]}{[0.52, 0.66]} & \vcii{0.58 / 0.57}{[0.49, 0.67]}{[0.49, 0.65]} & \vcii{\textbf{\qb{0.62}} / \textbf{\qb{0.62}}}{[0.54, 0.71]}{[0.54, 0.69]} & \vcii{0.60 / 0.59}{[0.51, 0.69]}{[0.51, 0.68]} & \vcii{0.51 / --}{[0.25, 0.77]}{--} & \vcii{\textbf{\qb{0.60}} / --}{[0.34, 0.86]}{--} & \vcii{0.45 / --}{[0.19, 0.71]}{--} & \vcii{0.57 / --}{[0.31, 0.83]}{--} \\
\quad \bryceG{} & -- & -- & -- & -- & \vcii{\textbf{0.52} / 0.53}{[0.25, 0.78]}{[0.34, 0.72]} & \vcii{0.57 / 0.58}{[0.30, 0.84]}{[0.34, 0.83]} & \vcii{0.54 / 0.57}{[0.27, 0.80]}{[0.39, 0.75]} & \vcii{\textbf{0.58} / \qb{0.60}}{[0.31, 0.84]}{[0.39, 0.81]} \\
\quad \mgB{} & \vcii{0.56 / 0.56}{[0.47, 0.65]}{[0.48, 0.63]} & \vcii{0.56 / 0.56}{[0.47, 0.65]}{[0.48, 0.63]} & \vcii{0.54 / 0.54}{[0.46, 0.63]}{[0.47, 0.61]} & \vcii{\textbf{0.61} / \textbf{0.60}}{[0.52, 0.70]}{[0.53, 0.67]} & \vcii{0.50 / --}{[0.30, 0.70]}{--} & \vcii{0.45 / --}{[0.23, 0.68]}{--} & \vcii{\textbf{0.59} / --}{[0.40, 0.78]}{--} & \vcii{0.55 / --}{[0.46, 0.63]}{--} \\
\quad \mgI{} & \vcii{\textbf{0.60} / \textbf{0.59}}{[0.52, 0.68]}{[0.52, 0.66]} & \vcii{\textbf{\qb{0.62}} / \textbf{0.60}}{[0.53, 0.70]}{[0.52, 0.67]} & \vcii{0.58 / 0.58}{[0.50, 0.67]}{[0.51, 0.65]} & \vcii{0.56 / 0.56}{[0.47, 0.65]}{[0.49, 0.64]} & \vcii{0.50 / --}{[0.26, 0.73]}{--} & \vcii{0.42 / --}{[0.18, 0.65]}{--} & \vcii{0.41 / --}{[0.17, 0.65]}{--} & \vcii{0.46 / --}{[0.22, 0.70]}{--} \\
\bottomrule
\end{tabular}}
\caption{CPTAC, external test sets (TCGA: the paper's table of discrimination). Discrimination of the four agents: AUC / C-index for every combination of modalities (see checkmarks). Below each pair are the 95\% intervals of the AUC (upper) and of the C-index (lower): delete-d jackknife, 1{,}000 random subsets each leaving out 10\% of patients, stratified by outcome. Bold: the best AUC and the best C-index of the cohort per column. Underlined: the best of each quadrant (study, and patients without and with imaging). \bryceG{} differs from \bryceM{} and \bryceB{} only where the imaging is used. Paired differences between the agents, and what each modality adds over the clinical parameters, with 95\% intervals: Supplementary Tables S2 and S3.}
\label{tab:scptac}
\end{table*}

\begin{table*}[t]
\providecommand{\vcii}[3]{\begin{tabular}[c]{@{}c@{}}#1\\[-3.5pt]{\scriptsize #2}\\[-4pt]{\scriptsize #3}\end{tabular}}
\centering\small\setlength{\tabcolsep}{3.2pt}
\resizebox{\textwidth}{!}{%
\begin{tabular}{@{}lcccccccc@{}}
\toprule
\emph{$\Delta$AUC / $\Delta$C-index} & \multicolumn{4}{c}{patients with both RNA modalities} & \multicolumn{4}{c}{patients with all three modalities} \\
\cmidrule(lr){2-5}\cmidrule(l){6-9}
\quad clinical parameters & \checkmark & \checkmark & \checkmark & \checkmark & \checkmark & \checkmark & \checkmark & \checkmark \\
\quad virtual RNA & {\color{black!30}$\cdot$} & \checkmark & {\color{black!30}$\cdot$} & \checkmark & {\color{black!30}$\cdot$} & \checkmark & {\color{black!30}$\cdot$} & \checkmark \\
\quad measured RNA & {\color{black!30}$\cdot$} & {\color{black!30}$\cdot$} & \checkmark & \checkmark & {\color{black!30}$\cdot$} & {\color{black!30}$\cdot$} & \checkmark & \checkmark \\
\quad imaging (CT, MRI) & {\color{black!30}$\cdot$} & {\color{black!30}$\cdot$} & {\color{black!30}$\cdot$} & {\color{black!30}$\cdot$} & \checkmark & \checkmark & \checkmark & \checkmark \\
\midrule
\multicolumn{9}{@{}l}{\emph{ccRCC: TCGA-KIRC, 5-fold cross-validation}} \\
\quad \mgB{} $-$ \bryceM{} & \vcii{\textbf{+0.03} / \textbf{+0.02}}{[0.01, 0.06]}{[0.00, 0.05]} & \vcii{$-$0.05 / \textbf{$-$0.05}}{[$-$0.11, 0.00]}{[$-$0.10, $-$0.01]} & \vcii{$-$0.03 / $-$0.04}{[$-$0.09, 0.02]}{[$-$0.09, 0.01]} & \vcii{$-$0.02 / $-$0.03}{[$-$0.08, 0.03]}{[$-$0.08, 0.01]} & \vcii{$-$0.01 / $-$0.00}{[$-$0.05, 0.03]}{[$-$0.04, 0.03]} & \vcii{$-$0.05 / \textbf{$-$0.05}}{[$-$0.11, 0.01]}{[$-$0.10, $-$0.00]} & \vcii{$-$0.09 / \textbf{$-$0.10}}{[$-$0.19, 0.01]}{[$-$0.18, $-$0.02]} & \vcii{$-$0.05 / $-$0.05}{[$-$0.13, 0.04]}{[$-$0.12, 0.02]} \\
\quad \mgI{} $-$ \bryceM{} & \vcii{\textbf{+0.01} / +0.01}{[0.00, 0.03]}{[$-$0.00, 0.02]} & \vcii{\textbf{$-$0.04} / \textbf{$-$0.03}}{[$-$0.08, $-$0.01]}{[$-$0.07, $-$0.00]} & \vcii{$-$0.01 / $-$0.01}{[$-$0.03, 0.02]}{[$-$0.04, 0.01]} & \vcii{$-$0.02 / $-$0.03}{[$-$0.06, 0.02]}{[$-$0.06, 0.01]} & \vcii{+0.01 / $-$0.01}{[$-$0.04, 0.05]}{[$-$0.06, 0.04]} & \vcii{$-$0.03 / $-$0.03}{[$-$0.07, 0.01]}{[$-$0.07, 0.00]} & \vcii{$-$0.05 / \textbf{$-$0.06}}{[$-$0.10, 0.01]}{[$-$0.11, $-$0.00]} & \vcii{$-$0.00 / $-$0.01}{[$-$0.05, 0.04]}{[$-$0.05, 0.03]} \\
\quad \mgB{} $-$ \bryceG{} & -- & -- & -- & -- & \vcii{$-$0.03 / $-$0.01}{[$-$0.09, 0.04]}{[$-$0.07, 0.04]} & \vcii{$-$0.06 / $-$0.05}{[$-$0.14, 0.02]}{[$-$0.12, 0.01]} & \vcii{$-$0.09 / \textbf{$-$0.09}}{[$-$0.19, 0.01]}{[$-$0.17, $-$0.01]} & \vcii{$-$0.06 / $-$0.05}{[$-$0.13, 0.02]}{[$-$0.12, 0.02]} \\
\quad \mgI{} $-$ \bryceG{} & -- & -- & -- & -- & \vcii{$-$0.01 / $-$0.02}{[$-$0.09, 0.06]}{[$-$0.08, 0.05]} & \vcii{$-$0.04 / $-$0.04}{[$-$0.11, 0.03]}{[$-$0.09, 0.02]} & \vcii{$-$0.05 / $-$0.05}{[$-$0.11, 0.02]}{[$-$0.11, 0.02]} & \vcii{$-$0.01 / $-$0.01}{[$-$0.07, 0.04]}{[$-$0.06, 0.04]} \\
\midrule
\multicolumn{9}{@{}l}{\emph{ccRCC: CPTAC-CCRCC, external}} \\
\quad \mgB{} $-$ \bryceM{} & \vcii{$-$0.01 / $-$0.00}{[$-$0.02, 0.01]}{[$-$0.02, 0.01]} & \vcii{\textbf{$-$0.13} / \textbf{$-$0.11}}{[$-$0.21, $-$0.04]}{[$-$0.18, $-$0.04]} & \vcii{$-$0.06 / \textbf{$-$0.05}}{[$-$0.12, 0.01]}{[$-$0.10, $-$0.00]} & \vcii{$-$0.08 / $-$0.07}{[$-$0.17, 0.02]}{[$-$0.15, 0.01]} & \vcii{+0.01 / +0.01}{[$-$0.09, 0.12]}{[$-$0.06, 0.08]} & \vcii{$-$0.04 / $-$0.04}{[$-$0.15, 0.07]}{[$-$0.13, 0.04]} & \vcii{$-$0.04 / $-$0.04}{[$-$0.19, 0.10]}{[$-$0.17, 0.09]} & \vcii{$-$0.06 / $-$0.06}{[$-$0.18, 0.07]}{[$-$0.16, 0.04]} \\
\quad \mgI{} $-$ \bryceM{} & \vcii{+0.00 / $-$0.00}{[$-$0.01, 0.01]}{[$-$0.01, 0.01]} & \vcii{\textbf{$-$0.07} / \textbf{$-$0.06}}{[$-$0.13, $-$0.00]}{[$-$0.11, $-$0.01]} & \vcii{$-$0.01 / $-$0.02}{[$-$0.06, 0.04]}{[$-$0.06, 0.02]} & \vcii{$-$0.03 / $-$0.03}{[$-$0.10, 0.04]}{[$-$0.10, 0.03]} & \vcii{+0.03 / +0.02}{[$-$0.07, 0.13]}{[$-$0.06, 0.11]} & \vcii{$-$0.01 / $-$0.01}{[$-$0.13, 0.11]}{[$-$0.12, 0.09]} & \vcii{+0.06 / +0.04}{[$-$0.04, 0.16]}{[$-$0.06, 0.13]} & \vcii{$-$0.03 / $-$0.04}{[$-$0.13, 0.08]}{[$-$0.12, 0.05]} \\
\quad \mgB{} $-$ \bryceG{} & -- & -- & -- & -- & \vcii{\textbf{+0.09} / +0.06}{[0.00, 0.17]}{[$-$0.02, 0.15]} & \vcii{+0.03 / +0.02}{[$-$0.08, 0.14]}{[$-$0.07, 0.10]} & \vcii{$-$0.01 / $-$0.00}{[$-$0.15, 0.13]}{[$-$0.12, 0.11]} & \vcii{+0.01 / $-$0.01}{[$-$0.11, 0.13]}{[$-$0.10, 0.09]} \\
\quad \mgI{} $-$ \bryceG{} & -- & -- & -- & -- & \vcii{\textbf{+0.11} / \textbf{+0.08}}{[0.03, 0.19]}{[0.01, 0.15]} & \vcii{+0.06 / +0.05}{[$-$0.03, 0.15]}{[$-$0.02, 0.12]} & \vcii{+0.09 / +0.07}{[$-$0.00, 0.19]}{[$-$0.00, 0.15]} & \vcii{+0.04 / +0.01}{[$-$0.08, 0.15]}{[$-$0.08, 0.10]} \\
\midrule
\multicolumn{9}{@{}l}{\emph{GBM: TCGA-GBM, 5-fold cross-validation}} \\
\quad \mgB{} $-$ \bryceB{} & \vcii{+0.01 / $-$0.01}{[$-$0.06, 0.07]}{[$-$0.06, 0.04]} & \vcii{$-$0.04 / $-$0.06}{[$-$0.13, 0.06]}{[$-$0.14, 0.01]} & \vcii{$-$0.04 / $-$0.05}{[$-$0.14, 0.06]}{[$-$0.13, 0.04]} & \vcii{$-$0.00 / $-$0.02}{[$-$0.08, 0.08]}{[$-$0.09, 0.05]} & \vcii{$-$0.09 / \textbf{$-$0.07}}{[$-$0.19, 0.00]}{[$-$0.14, $-$0.01]} & \vcii{\textbf{$-$0.20} / \textbf{$-$0.14}}{[$-$0.37, $-$0.02]}{[$-$0.26, $-$0.01]} & \vcii{$-$0.07 / $-$0.05}{[$-$0.28, 0.14]}{[$-$0.22, 0.12]} & \vcii{$-$0.09 / $-$0.08}{[$-$0.28, 0.10]}{[$-$0.25, 0.09]} \\
\quad \mgI{} $-$ \bryceB{} & \vcii{$-$0.03 / $-$0.01}{[$-$0.07, 0.02]}{[$-$0.04, 0.01]} & \vcii{$-$0.05 / \textbf{$-$0.05}}{[$-$0.11, 0.01]}{[$-$0.09, $-$0.00]} & \vcii{\textbf{$-$0.08} / $-$0.06}{[$-$0.14, $-$0.01]}{[$-$0.11, 0.00]} & \vcii{$-$0.04 / $-$0.02}{[$-$0.10, 0.02]}{[$-$0.06, 0.03]} & \vcii{$-$0.03 / $-$0.03}{[$-$0.10, 0.04]}{[$-$0.07, 0.01]} & \vcii{$-$0.10 / $-$0.09}{[$-$0.25, 0.04]}{[$-$0.20, 0.02]} & \vcii{+0.04 / +0.03}{[$-$0.11, 0.19]}{[$-$0.09, 0.15]} & \vcii{+0.05 / $-$0.00}{[$-$0.09, 0.20]}{[$-$0.12, 0.11]} \\
\quad \mgB{} $-$ \bryceG{} & -- & -- & -- & -- & \vcii{$-$0.03 / $-$0.04}{[$-$0.13, 0.06]}{[$-$0.11, 0.03]} & \vcii{$-$0.11 / $-$0.09}{[$-$0.31, 0.08]}{[$-$0.23, 0.05]} & \vcii{$-$0.01 / $-$0.02}{[$-$0.24, 0.21]}{[$-$0.19, 0.15]} & \vcii{$-$0.01 / $-$0.03}{[$-$0.23, 0.20]}{[$-$0.21, 0.15]} \\
\quad \mgI{} $-$ \bryceG{} & -- & -- & -- & -- & \vcii{+0.02 / +0.01}{[$-$0.03, 0.08]}{[$-$0.03, 0.05]} & \vcii{$-$0.02 / $-$0.04}{[$-$0.17, 0.13]}{[$-$0.13, 0.05]} & \vcii{+0.09 / +0.06}{[$-$0.04, 0.22]}{[$-$0.03, 0.16]} & \vcii{+0.12 / +0.05}{[$-$0.05, 0.30]}{[$-$0.08, 0.17]} \\
\midrule
\multicolumn{9}{@{}l}{\emph{GBM: CPTAC-GBM, external}} \\
\quad \mgB{} $-$ \bryceB{} & \vcii{$-$0.04 / $-$0.03}{[$-$0.10, 0.02]}{[$-$0.08, 0.02]} & \vcii{$-$0.02 / $-$0.01}{[$-$0.11, 0.08]}{[$-$0.10, 0.07]} & \vcii{$-$0.08 / $-$0.08}{[$-$0.18, 0.02]}{[$-$0.16, 0.01]} & \vcii{+0.01 / +0.00}{[$-$0.08, 0.10]}{[$-$0.07, 0.08]} & \vcii{$-$0.01 / --}{[$-$0.28, 0.27]}{--} & \vcii{$-$0.15 / --}{[$-$0.51, 0.22]}{--} & \vcii{+0.14 / --}{[$-$0.13, 0.41]}{--} & \vcii{$-$0.02 / --}{[$-$0.27, 0.23]}{--} \\
\quad \mgI{} $-$ \bryceB{} & \vcii{+0.00 / +0.00}{[0.00, 0.00]}{[0.00, 0.00]} & \vcii{+0.04 / +0.03}{[$-$0.02, 0.10]}{[$-$0.02, 0.07]} & \vcii{$-$0.04 / \textbf{$-$0.04}}{[$-$0.09, 0.00]}{[$-$0.07, $-$0.00]} & \vcii{$-$0.04 / $-$0.03}{[$-$0.11, 0.03]}{[$-$0.09, 0.03]} & \vcii{$-$0.01 / --}{[$-$0.19, 0.17]}{--} & \vcii{$-$0.18 / --}{[$-$0.40, 0.03]}{--} & \vcii{$-$0.05 / --}{[$-$0.26, 0.17]}{--} & \vcii{$-$0.11 / --}{[$-$0.33, 0.11]}{--} \\
\quad \mgB{} $-$ \bryceG{} & -- & -- & -- & -- & \vcii{$-$0.02 / $-$0.04}{[$-$0.26, 0.22]}{[$-$0.22, 0.15]} & \vcii{$-$0.12 / $-$0.11}{[$-$0.43, 0.19]}{[$-$0.44, 0.21]} & \vcii{+0.05 / +0.01}{[$-$0.17, 0.28]}{[$-$0.13, 0.16]} & \vcii{$-$0.03 / $-$0.07}{[$-$0.29, 0.22]}{[$-$0.27, 0.13]} \\
\quad \mgI{} $-$ \bryceG{} & -- & -- & -- & -- & \vcii{$-$0.02 / +0.05}{[$-$0.14, 0.09]}{[$-$0.04, 0.15]} & \vcii{\textbf{$-$0.15} / $-$0.09}{[$-$0.29, $-$0.02]}{[$-$0.21, 0.04]} & \vcii{$-$0.13 / $-$0.07}{[$-$0.27, 0.01]}{[$-$0.19, 0.05]} & \vcii{$-$0.12 / $-$0.07}{[$-$0.26, 0.03]}{[$-$0.23, 0.10]} \\
\bottomrule
\end{tabular}}
\caption{Paired differences in discrimination, MedGemma minus \bryce{} (negative: MedGemma predicts worse), for every combination of modalities of Table~1 of the paper (TCGA) and Table~\ref{tab:scptac} (CPTAC), on the same patients: AUC / C-index, and below each pair the 95\% intervals of the AUC difference (upper) and of the C-index difference (lower), from the same delete-d jackknife subsets as the agents' own intervals. Bold: the interval excludes 0. Against \bryceG{} only where the imaging is used.}
\label{tab:sdiff}
\end{table*}

\begin{table*}[t]
\providecommand{\vci}[2]{\begin{tabular}[c]{@{}c@{}}#1\\[-3.5pt]{\scriptsize #2}\end{tabular}}
\centering\small\setlength{\tabcolsep}{4pt}
\begin{tabular*}{\textwidth}{@{\extracolsep{\fill}}lccccccc@{}}
\toprule
\emph{$\Delta$AUC over clinical} & \multicolumn{3}{c}{patients with both RNA modalities} & \multicolumn{4}{c}{patients with all three modalities} \\
\cmidrule(lr){2-4}\cmidrule(l){5-8}
\quad clinical parameters & \checkmark & \checkmark & \checkmark & \checkmark & \checkmark & \checkmark & \checkmark \\
\quad virtual RNA & \checkmark & {\color{black!30}$\cdot$} & \checkmark & {\color{black!30}$\cdot$} & \checkmark & {\color{black!30}$\cdot$} & \checkmark \\
\quad measured RNA & {\color{black!30}$\cdot$} & \checkmark & \checkmark & {\color{black!30}$\cdot$} & {\color{black!30}$\cdot$} & \checkmark & \checkmark \\
\quad imaging (CT, MRI) & {\color{black!30}$\cdot$} & {\color{black!30}$\cdot$} & {\color{black!30}$\cdot$} & \checkmark & \checkmark & \checkmark & \checkmark \\
\midrule
\multicolumn{8}{@{}l}{\emph{ccRCC: TCGA-KIRC, 5-fold cross-validation}} \\
\quad \bryceM{} & \vci{+0.03}{[$-$0.00, 0.06]} & \vci{\textbf{+0.04}}{[0.00, 0.07]} & \vci{\textbf{+0.05}}{[0.01, 0.09]} & \vci{+0.03}{[$-$0.00, 0.07]} & \vci{\textbf{+0.06}}{[0.01, 0.10]} & \vci{\textbf{+0.09}}{[0.03, 0.16]} & \vci{\textbf{+0.09}}{[0.03, 0.15]} \\
\quad \bryceG{} & -- & -- & -- & \vci{+0.05}{[$-$0.01, 0.11]} & \vci{+0.07}{[$-$0.00, 0.14]} & \vci{\textbf{+0.09}}{[0.03, 0.16]} & \vci{\textbf{+0.10}}{[0.02, 0.18]} \\
\quad \mgB{} & \vci{\textbf{$-$0.06}}{[$-$0.11, $-$0.01]} & \vci{$-$0.03}{[$-$0.09, 0.03]} & \vci{$-$0.01}{[$-$0.07, 0.05]} & \vci{$-$0.00}{[$-$0.03, 0.03]} & \vci{$-$0.02}{[$-$0.07, 0.03]} & \vci{$-$0.02}{[$-$0.10, 0.06]} & \vci{+0.02}{[$-$0.06, 0.10]} \\
\quad \mgI{} & \vci{\textbf{$-$0.03}}{[$-$0.05, $-$0.00]} & \vci{+0.02}{[$-$0.01, 0.05]} & \vci{+0.01}{[$-$0.03, 0.06]} & \vci{+0.00}{[$-$0.02, 0.03]} & \vci{$-$0.01}{[$-$0.04, 0.02]} & \vci{+0.01}{[$-$0.03, 0.05]} & \vci{+0.05}{[$-$0.00, 0.11]} \\
\midrule
\multicolumn{8}{@{}l}{\emph{ccRCC: CPTAC-CCRCC, external}} \\
\quad \bryceM{} & \vci{+0.04}{[$-$0.01, 0.09]} & \vci{+0.02}{[$-$0.05, 0.08]} & \vci{+0.04}{[$-$0.04, 0.11]} & \vci{+0.02}{[$-$0.07, 0.10]} & \vci{+0.01}{[$-$0.11, 0.14]} & \vci{$-$0.01}{[$-$0.12, 0.10]} & \vci{+0.01}{[$-$0.11, 0.13]} \\
\quad \bryceG{} & -- & -- & -- & \vci{$-$0.06}{[$-$0.13, 0.02]} & \vci{$-$0.06}{[$-$0.15, 0.03]} & \vci{$-$0.04}{[$-$0.14, 0.06]} & \vci{$-$0.05}{[$-$0.17, 0.06]} \\
\quad \mgB{} & \vci{\textbf{$-$0.08}}{[$-$0.14, $-$0.02]} & \vci{$-$0.03}{[$-$0.10, 0.03]} & \vci{$-$0.03}{[$-$0.10, 0.03]} & \vci{+0.02}{[$-$0.03, 0.08]} & \vci{$-$0.03}{[$-$0.12, 0.05]} & \vci{$-$0.06}{[$-$0.18, 0.06]} & \vci{$-$0.05}{[$-$0.11, 0.00]} \\
\quad \mgI{} & \vci{$-$0.03}{[$-$0.07, 0.01]} & \vci{+0.00}{[$-$0.04, 0.05]} & \vci{+0.00}{[$-$0.04, 0.05]} & \vci{\textbf{+0.06}}{[0.00, 0.11]} & \vci{+0.01}{[$-$0.03, 0.04]} & \vci{+0.06}{[$-$0.01, 0.13]} & \vci{$-$0.01}{[$-$0.07, 0.05]} \\
\midrule
\multicolumn{8}{@{}l}{\emph{GBM: TCGA-GBM, 5-fold cross-validation}} \\
\quad \bryceB{} & \vci{\textbf{+0.05}}{[0.01, 0.10]} & \vci{+0.01}{[$-$0.04, 0.06]} & \vci{+0.04}{[$-$0.02, 0.11]} & \vci{+0.04}{[$-$0.02, 0.10]} & \vci{\textbf{+0.11}}{[0.01, 0.21]} & \vci{+0.06}{[$-$0.07, 0.20]} & \vci{+0.09}{[$-$0.06, 0.23]} \\
\quad \bryceG{} & -- & -- & -- & \vci{$-$0.01}{[$-$0.05, 0.03]} & \vci{+0.02}{[$-$0.08, 0.13]} & \vci{+0.00}{[$-$0.11, 0.11]} & \vci{+0.01}{[$-$0.16, 0.17]} \\
\quad \mgB{} & \vci{+0.01}{[$-$0.06, 0.08]} & \vci{$-$0.04}{[$-$0.11, 0.04]} & \vci{+0.03}{[$-$0.04, 0.11]} & \vci{+0.01}{[$-$0.05, 0.07]} & \vci{$-$0.07}{[$-$0.21, 0.07]} & \vci{+0.01}{[$-$0.16, 0.19]} & \vci{+0.02}{[$-$0.13, 0.16]} \\
\quad \mgI{} & \vci{+0.03}{[$-$0.02, 0.07]} & \vci{$-$0.04}{[$-$0.11, 0.03]} & \vci{+0.03}{[$-$0.03, 0.10]} & \vci{+0.01}{[$-$0.04, 0.07]} & \vci{$-$0.03}{[$-$0.12, 0.06]} & \vci{+0.06}{[$-$0.01, 0.14]} & \vci{\textbf{+0.10}}{[0.01, 0.19]} \\
\midrule
\multicolumn{8}{@{}l}{\emph{GBM: CPTAC-GBM, external}} \\
\quad \bryceB{} & \vci{$-$0.03}{[$-$0.08, 0.03]} & \vci{+0.02}{[$-$0.02, 0.06]} & \vci{$-$0.00}{[$-$0.06, 0.06]} & \vci{+0.03}{[$-$0.15, 0.21]} & \vci{+0.12}{[$-$0.08, 0.33]} & \vci{$-$0.02}{[$-$0.21, 0.16]} & \vci{+0.09}{[$-$0.13, 0.31]} \\
\quad \bryceG{} & -- & -- & -- & \vci{+0.04}{[$-$0.08, 0.16]} & \vci{+0.10}{[$-$0.03, 0.22]} & \vci{+0.06}{[$-$0.06, 0.17]} & \vci{+0.10}{[$-$0.03, 0.23]} \\
\quad \mgB{} & \vci{+0.00}{[$-$0.10, 0.10]} & \vci{$-$0.02}{[$-$0.13, 0.10]} & \vci{+0.05}{[$-$0.06, 0.15]} & \vci{$-$0.03}{[$-$0.24, 0.18]} & \vci{$-$0.08}{[$-$0.34, 0.19]} & \vci{+0.06}{[$-$0.20, 0.31]} & \vci{+0.01}{[$-$0.21, 0.23]} \\
\quad \mgI{} & \vci{+0.01}{[$-$0.02, 0.05]} & \vci{$-$0.02}{[$-$0.05, 0.01]} & \vci{$-$0.04}{[$-$0.09, 0.01]} & \vci{+0.02}{[$-$0.02, 0.06]} & \vci{$-$0.06}{[$-$0.14, 0.02]} & \vci{$-$0.07}{[$-$0.19, 0.06]} & \vci{$-$0.02}{[$-$0.06, 0.03]} \\
\bottomrule
\end{tabular*}
\caption{What each combination of modalities adds to each agent's AUC over the clinical parameters alone, on the same patients (paired): those with both RNA modalities (left) or with all three (right; GBM's imaging-only column: every patient with an MRI), with 95\% intervals (delete-d jackknife, as in Table~1 of the paper). Bold: the interval excludes 0. \bryceG{} only where the imaging is used.}
\label{tab:sgain}
\end{table*}

\begin{table*}[t]
\providecommand{\vci}[2]{\begin{tabular}[c]{@{}c@{}}#1\\[-3.5pt]{\scriptsize #2}\end{tabular}}
\providecommand{\hd}[1]{\begin{tabular}[b]{@{}c@{}}#1\end{tabular}}
\centering\small\setlength{\tabcolsep}{4pt}
\begin{tabular*}{\textwidth}{@{\extracolsep{\fill}}lcccc@{}}
\toprule
& \multicolumn{2}{c}{TCGA} & \multicolumn{2}{c}{CPTAC} \\
\cmidrule(lr){2-3}\cmidrule(l){4-5}
& \hd{vs \bryce{}\\[-2pt]{\scriptsize MERLIN/BrainG3N}} & \hd{vs \bryce{}\\[-2pt]{\scriptsize MedGemma}} & \hd{vs \bryce{}\\[-2pt]{\scriptsize MERLIN/BrainG3N}} & \hd{vs \bryce{}\\[-2pt]{\scriptsize MedGemma}} \\
\midrule
\multicolumn{5}{@{}l}{\emph{ccRCC}} \\
\quad \mgB{} & \vci{\textbf{+19.6}}{[5.2, 34.1]} & \vci{\textbf{+19.6}}{[3.7, 35.5]} & \vci{\textbf{+40.3}}{[15.6, 65.0]} & \vci{+32.7}{[$-$3.7, 69.1]} \\
\quad \mgI{} & \vci{\textbf{+24.9}}{[14.2, 35.5]} & \vci{\textbf{+24.8}}{[11.0, 38.7]} & \vci{+7.5}{[$-$22.3, 37.3]} & \vci{$-$0.1}{[$-$32.3, 32.1]} \\
\midrule
\multicolumn{5}{@{}l}{\emph{GBM}} \\
\quad \mgB{} & \vci{+2.1}{[$-$0.9, 5.2]} & \vci{+1.8}{[$-$0.8, 4.5]} & \vci{+1.4}{[$-$2.4, 5.2]} & \vci{+0.0}{[$-$4.6, 4.7]} \\
\quad \mgI{} & \vci{+0.9}{[$-$1.5, 3.4]} & \vci{+0.6}{[$-$1.6, 2.9]} & \vci{+3.8}{[$-$0.7, 8.3]} & \vci{+2.4}{[$-$1.9, 6.7]} \\
\bottomrule
\end{tabular*}
\caption{The sequential task: MedGemma's spend plus harm minus that of \bryce{} with either imaging probe, in USD 1{,}000 per patient (positive: MedGemma does worse), on the patients of Table~\ref{tab:seq}, with paired 95\% intervals. Bold: the interval excludes 0.}
\label{tab:sseqdiff}
\end{table*}

\begin{table*}[t]
\centering\small\setlength{\tabcolsep}{4pt}
\begin{tabular*}{\textwidth}{@{\extracolsep{\fill}}llrcccc@{}}
\toprule
& & & \multicolumn{2}{c}{ccRCC} & \multicolumn{2}{c}{GBM} \\
\cmidrule(lr){4-5}\cmidrule(l){6-7}
Programme & Source & genes & measured & virtual & measured & virtual \\
\midrule
Angiogenesis & MSigDB Hallmark \citep{liberzon2015hallmark} & 36 & \checkmark & \checkmark & \checkmark & {\color{black!30}$\cdot$} \\
E2F Targets & MSigDB Hallmark \citep{liberzon2015hallmark} & 187 & \checkmark & \checkmark & \checkmark & {\color{black!30}$\cdot$} \\
Epithelial Mesenchymal Transition & MSigDB Hallmark \citep{liberzon2015hallmark} & 194 & \checkmark & \checkmark & \checkmark & \checkmark \\
G2-M Checkpoint & MSigDB Hallmark \citep{liberzon2015hallmark} & 182 & \checkmark & \checkmark & \checkmark & \checkmark \\
Glycolysis & MSigDB Hallmark \citep{liberzon2015hallmark} & 195 & \checkmark & \checkmark & \checkmark & {\color{black!30}$\cdot$} \\
Hypoxia & MSigDB Hallmark \citep{liberzon2015hallmark} & 189 & \checkmark & \checkmark & \checkmark & \checkmark \\
IL-6/JAK/STAT3 Signaling & MSigDB Hallmark \citep{liberzon2015hallmark} & 87 &  &  & \checkmark & {\color{black!30}$\cdot$} \\
Inflammatory Response & MSigDB Hallmark \citep{liberzon2015hallmark} & 197 & \checkmark & \checkmark & \checkmark & \checkmark \\
Interferon Gamma Response & MSigDB Hallmark \citep{liberzon2015hallmark} & 193 & \checkmark & \checkmark & \checkmark & \checkmark \\
Oxidative Phosphorylation & MSigDB Hallmark \citep{liberzon2015hallmark} & 181 & \checkmark & \checkmark &  &  \\
TGF-beta Signaling & MSigDB Hallmark \citep{liberzon2015hallmark} & 54 & \checkmark & \checkmark & \checkmark & {\color{black!30}$\cdot$} \\
TNF-alpha Signaling via NF-kB & MSigDB Hallmark \citep{liberzon2015hallmark} & 195 &  &  & \checkmark & {\color{black!30}$\cdot$} \\
mTORC1 Signaling & MSigDB Hallmark \citep{liberzon2015hallmark} & 191 & \checkmark & \checkmark & \checkmark & {\color{black!30}$\cdot$} \\
CD8 T (cell type) & LM22 (CIBERSORT) \citep{newman2015cibersort} & 14 & \checkmark & \checkmark & \checkmark & {\color{black!30}$\cdot$} \\
M2 macrophage (cell type) & LM22 (CIBERSORT) \citep{newman2015cibersort} & 16 &  &  & \checkmark & {\color{black!30}$\cdot$} \\
IMmotion151 T-effector (Teff) & IMmotion151 \citep{motzer2020immotion151} & 5 & \checkmark & \checkmark &  &  \\
IMmotion151 angiogenesis (Angio) & IMmotion151 \citep{motzer2020immotion151} & 6 & \checkmark & \checkmark &  &  \\
IMmotion151 myeloid inflammation & IMmotion151 \citep{motzer2020immotion151} & 6 & \checkmark & {\color{black!30}$\cdot$} &  &  \\
Classical subtype (Verhaak) & subtype markers \citep{verhaak2010gbm} & 8 &  &  & \checkmark & {\color{black!30}$\cdot$} \\
Mesenchymal subtype (Verhaak) & subtype markers \citep{verhaak2010gbm} & 7 &  &  & \checkmark & {\color{black!30}$\cdot$} \\
Proneural subtype (Verhaak) & subtype markers \citep{verhaak2010gbm} & 7 &  &  & \checkmark & {\color{black!30}$\cdot$} \\
Proliferation & curated markers & 7 & \checkmark & \checkmark & \checkmark & {\color{black!30}$\cdot$} \\
cytolytic (cell type) & curated markers & 11 & \checkmark & \checkmark &  &  \\
endothelial (cell type) & curated markers & 12 & \checkmark & \checkmark & \checkmark & {\color{black!30}$\cdot$} \\
fibroblasts (cell type) & curated markers & 12 & \checkmark & \checkmark &  &  \\
stemness (cell type) & curated markers & 12 &  &  & \checkmark & {\color{black!30}$\cdot$} \\
\bottomrule
\end{tabular*}
\caption{The gene programmes that summarize both RNA profiles, for every agent: check marks show where a programme is scored (measured RNA: 19 in ccRCC, 20 in GBM; virtual RNA: 18 and 5). Within each cohort, every gene is standardized across patients, a programme's value is the mean over its genes, and that mean is standardized again (shown to MedGemma to one decimal). Virtual RNA uses only the genes SEQUOIA predicts with a correlation of at least 0.3 on held-out TCGA patients, and a programme needs 3 such genes. LM22 (CIBERSORT): each gene of the signature matrix assigned to the lineage with the highest summed weight (CD8 T includes the $\gamma\delta$ T cells). Curated markers: fibroblasts (COL1A1, COL1A2, COL3A1, COL5A1, COL6A3, DCN, LUM, PDGFRB, FAP, THY1, POSTN, FN1), endothelial (PECAM1, CDH5, VWF, CLDN5, KDR, FLT1, TEK, ENG, EMCN, CD34, ROBO4, TIE1), cytolytic (GZMA, GZMB, GZMH, GZMK, PRF1, GNLY, NKG7, KLRD1, KLRK1, IFNG, FASLG), stemness (SOX2, POU5F1, NANOG, LIN28A, LIN28B, DPPA4, SALL4, MYCN, KLF4, TERT, PROM1, EPCAM), proliferation (MKI67, TOP2A, BIRC5, CCNB1, CDK1, MCM2, PCNA).}
\label{tab:sprogrammes}
\end{table*}

\begin{table*}[t]
\centering\small\setlength{\tabcolsep}{4pt}
\begin{tabularx}{\textwidth}{@{}>{\raggedright\arraybackslash}p{3.6cm}r@{\hspace{10pt}}X@{}}
\toprule
& USD & Basis \\
\midrule
\multicolumn{3}{@{}l}{\emph{Harms of the decision (regret per patient)}} \\
Surveillance, recurrence & 276{,}000 & value of adjuvant therapy to a patient who would have a recurrence, $(\lambda\,\Delta Q + S)/p = 387$k, less its drug cost $D$: $\Delta Q = 0.90$ QALY \citep{schur2024ce}, $\lambda = 105.3$k per QALY \citep{weiss2025ce}, $p = 0.371$ recurrence or death by 3 years on placebo \citep{choueiri2024os}, and $S = D - \Delta C = 48.7$k, with $\Delta C = 61.9$k the incremental lifetime cost of adjuvant therapy in the Swiss analysis \citep{schur2024ce}, so that treating every patient has the net benefit $\lambda\,\Delta Q - \Delta C$ of that analysis \\
Adjuvant, no recurrence & 111{,}000 & one year of pembrolizumab at list price \citep{nice2022ta830}; its side effects are not included, so this is a lower bound \\
Treatment threshold & 28.7\% & adjuvant has the lower expected harm above $\frac{111}{276+111}$ \\
Tumour-board margin & 30{,}000 & both actions' expected harms within this: a close call \\
\midrule
\multicolumn{3}{@{}l}{\emph{Modality prices (base; the sensitivity analysis sweeps them)}} \\
CT & 0 & preoperative contrast CT is standard staging \citep{ljungberg2022eau}; the MERLIN read is compute only, and the CT is given to every patient \\
Virtual RNA & 25 & sweep 5--100. Predicted from the H\&E slide, which exists; digitising a case costs USD 7--50 \citep{matiasguiu2025dp}, plus minutes of GPU time \\
Measured RNA & 1{,}500 & sweep 100--3{,}000. Targeted sequencing panels cost USD 451--1,340 per sample (2019 dollars) \citep{kumar2022ngs}, plus pathology review and reporting; about 3 weeks \\
\bottomrule
\end{tabularx}
\caption{Harms and prices, the same for all agents, in US dollars (2022; amounts from other currencies converted at the Federal Reserve's 2022 average rates \citep{fed2023g5a}). Harms are regrets: the cost of an action relative to the better one, given the patient's untreated 3-year outcome. The benefit of adjuvant therapy goes only to patients who would have a recurrence, hence the division by $p$.}
\label{tab:costs}
\end{table*}

\begin{table*}[t]
\centering\small\setlength{\tabcolsep}{4pt}
\begin{tabularx}{\textwidth}{@{}>{\raggedright\arraybackslash}p{3.6cm}r@{\hspace{10pt}}X@{}}
\toprule
& USD & Basis \\
\midrule
\multicolumn{3}{@{}l}{\emph{Harms of the decision (regret per patient)}} \\
Standard course, death within 1 year & 10{,}000 & no survival gain in older patients \citep{roa2004abbreviated,khan2020cochrane}, but 15 more fractions and 21 more days of temozolomide, $\Delta C = 8.8$k (Medicare 2022 fee schedules, mean of freestanding and hospital rates, and drug prices \citep{cms2022pfs,cms2022opps,nadac2022}), and 3 more weeks on treatment, $\lambda\,\Delta Q_t = 0.8$k: $\Delta Q_t = 0.0575$ y $\times$ (0.887 $-$ 0.743) utility, $\lambda = 100$k per QALY \citep{chen2021shortce} \\
Short course, alive at 1 year & 19{,}000 & loses the benefit of full dose, hazard ratio 0.75 (age-adjusted; MRC BR2, 60\,Gy in 30 fractions against 45\,Gy in 20 without chemotherapy, assumed to carry over) \citep{bleehen1991mrc}, over the $L = 1.49$ further years of a 1-year survivor within 5 years of diagnosis \citep{grossman2010survival,stupp2009five}: $L(1 - 0.75) = 0.37$ life-years at 0.77 QALY each \citep{guzauskas2019ttf}, $\lambda\,\Delta Q_s = 28.5$k, less the $\Delta C + \lambda\,\Delta Q_t = 9.6$k it saves \\
Short-course threshold & 65.5\% & the short course has the lower expected harm above $\frac{19}{10+19}$ \\
Tumour-board margin & 2{,}000 & both actions' expected harms within this: a close call \\
\midrule
\multicolumn{3}{@{}l}{\emph{Modality prices (base; as for ccRCC)}} \\
MRI & 0 & the preoperative MRI is standard care \citep{weller2021eano}; the BrainG3N read is compute only, and every patient has it \\
Virtual RNA & 25 & sweep 5--100; as for ccRCC (Table~\ref{tab:costs}) \\
Measured RNA & 1{,}500 & sweep 100--3{,}000; as for ccRCC. Its turnaround of about 3 weeks could delay chemoradiation, which is not priced \\
\bottomrule
\end{tabularx}
\caption{GBM harms and prices, the same for all agents, in US dollars (2022), in the form of Table~\ref{tab:costs}: regrets against the better course given whether death occurs within 1 year. Standard: 60\,Gy in 30 fractions with temozolomide \citep{stupp2005tmz}; short course: 40\,Gy in 15 \citep{perry2017short}. Every source amount is in US dollars.}
\label{tab:costsgbm}
\end{table*}

\begin{table*}[t]
\centering\small\setlength{\tabcolsep}{3pt}
\resizebox{\textwidth}{!}{%
\begin{tabular}{@{}lcccccccccccc@{}}
\toprule
& \multicolumn{6}{c}{TCGA, 5-fold cross-validation} & \multicolumn{6}{c}{CPTAC, external} \\
\cmidrule(lr){2-7}\cmidrule(l){8-13}
& \multicolumn{2}{c}{log-loss, raw / recal.} & \multicolumn{2}{c}{harm} & \multicolumn{2}{c}{treated \%} & \multicolumn{2}{c}{log-loss, raw / recal.} & \multicolumn{2}{c}{harm} & \multicolumn{2}{c}{treated \%} \\
\cmidrule(lr){2-3}\cmidrule(lr){4-5}\cmidrule(lr){6-7}\cmidrule(lr){8-9}\cmidrule(lr){10-11}\cmidrule(l){12-13}
& no img. & img. & no img. & img. & no img. & img. & no img. & img. & no img. & img. & no img. & img. \\
\midrule
\multicolumn{13}{@{}l}{\emph{ccRCC}} \\
\quad \bryceM{} & \textbf{0.67} & \textbf{0.61} & 46.9 & 41.4 & 30 & 36 & 0.85 & \textbf{0.90} & 52.9 & \textbf{47.8} & 24 & 35 \\
\quad \bryceG{} & -- & \textbf{0.61} & -- & \textbf{40.8} & -- & 32 & -- & 1.02 & -- & 58.3 & -- & 35 \\
\quad \mgB{} & 1.13 / 0.68 & 0.98 / 0.68 & 70.7 & 66.3 & 78 & 79 & 1.06 / 0.95 & 1.09 / 1.05 & 78.2 & 76.4 & 73 & 70 \\
\quad \mgI{} & 0.78 / 0.67 & 0.74 / 0.66 & \textbf{46.3} & 47.9 & 39 & 55 & \textbf{0.83 / 0.86} & 0.96 / 1.00 & \textbf{52.4} & 61.4 & 42 & 57 \\
\midrule
\multicolumn{13}{@{}l}{\emph{GBM}} \\
\quad \bryceB{} & \textbf{0.97} & 1.05 & \textbf{5.0} & \textbf{5.5} & 26 & 38 & \textbf{1.00} & 1.07 & \textbf{4.6} & \textbf{6.0} & 22 & 43 \\
\quad \bryceG{} & -- & 1.12 & -- & 5.8 & -- & 27 & -- & \textbf{1.05} & -- & 7.9 & -- & 38 \\
\quad \mgB{} & 1.19 / 0.95 & 1.25 / 1.02 & 10.1 & 8.7 & 99 & 100 & 1.47 / 1.00 & 1.51 / 1.02 & 11.6 & 10.0 & 100 & 100 \\
\quad \mgI{} & 0.99 / 0.97 & \textbf{0.93 / 0.98} & 9.8 & 8.7 & 92 & 100 & 1.11 / 0.99 & 1.10 / 1.10 & 10.9 & 10.0 & 95 & 100 \\
\bottomrule
\end{tabular}}
\caption{Calibration and decisions of the direct task, from the clinical parameters and both RNA modalities, without (no img.) and with the imaging (img.; patients as in Table~1 of the paper and Table~\ref{tab:scptac}). Log-loss in bits, raw / Platt-recalibrated on TCGA; harm: realized harm of the agent's own action, USD 1{,}000 per patient; treated: share of patients for whom the agent chooses adjuvant therapy (ccRCC) or the short course (GBM). Bold: best of the study and cohort per column (log-loss: raw; not for the share treated).}
\label{tab:calib}
\end{table*}

\begin{table*}[t]
\centering\small\setlength{\tabcolsep}{4pt}
\begin{tabular*}{\textwidth}{@{\extracolsep{\fill}}lcccccccccccc@{}}
\toprule
& \multicolumn{6}{c}{TCGA, 5-fold cross-validation, pooled} & \multicolumn{6}{c}{CPTAC, external} \\
\cmidrule(lr){2-7}\cmidrule(l){8-13}
Policy & $n$ & vRNA \% & RNA \% & treated \% & spend & total & $n$ & vRNA \% & RNA \% & treated \% & spend & total \\
\midrule
\multicolumn{13}{@{}l}{\emph{ccRCC}} \\
\quad Acquire none & 103 & 0 & 0 & -- & 0 & 43.0 & 37 & 0 & 0 & -- & 0 & 47.8 \\
\quad Acquire all & 103 & 100 & 100 & -- & 1525 & 42.9 & 37 & 100 & 100 & -- & 1525 & 49.4 \\
\quad \bryceM{} & 103 & 21 & 8 & 36 & 122 & 37.8 & 37 & 30 & 19 & 38 & 291 & 51.1 \\
\quad \bryceG{} & 103 & 23 & 11 & 29 & 166 & 37.8 & 37 & 27 & 30 & 35 & 453 & 58.8 \\
\quad \mgB{} & 103 & 100 & 20 & 60 & 331 & 57.4 & 37 & 100 & 14 & 46 & 228 & 91.4 \\
\quad \mgI{} & 103 & 100 & 14 & 51 & 229 & 62.6 & 37 & 100 & 16 & 54 & 268 & 58.6 \\
\midrule
\multicolumn{13}{@{}l}{\emph{GBM}} \\
\quad Acquire none & 37 & 0 & 0 & -- & 0 & 5.6 & 21 & 0 & 0 & -- & 0 & 7.9 \\
\quad Acquire all & 37 & 100 & 100 & -- & 1525 & 7.1 & 21 & 100 & 100 & -- & 1525 & 7.5 \\
\quad \bryceB{} & 37 & 24 & 0 & 35 & 6 & 5.8 & 21 & 24 & 0 & 38 & 6 & 5.1 \\
\quad \bryceG{} & 37 & 24 & 0 & 24 & 6 & 6.1 & 21 & 19 & 0 & 38 & 5 & 6.5 \\
\quad \mgB{} & 37 & 100 & 8 & 62 & 147 & 8.0 & 21 & 100 & 0 & 38 & 25 & 6.5 \\
\quad \mgI{} & 37 & 100 & 11 & 43 & 187 & 6.8 & 21 & 100 & 10 & 57 & 168 & 8.9 \\
\bottomrule
\end{tabular*}
\caption{Sequential acquisition of modalities at base prices (imaging given; virtual RNA USD 25, then measured RNA USD 1{,}500, in both studies), on all patients with the three modalities. \bryce{}'s rows: its myopic value-of-information policy, which acquires a modality when its expected saving exceeds its price (Equation~1 of the paper). vRNA \%, RNA \%: share acquiring each modality; treated \%: share for whom the final action is adjuvant therapy (ccRCC) or the short course (GBM). Spend in USD; total (spend + realized harm) in USD 1{,}000 per patient. Paired differences between MedGemma and \bryce{}, with 95\% intervals: Table~\ref{tab:sseqdiff}.}
\label{tab:seq}
\end{table*}

\begin{table*}[t]
\centering\small\setlength{\tabcolsep}{4pt}
\begin{tabular*}{\textwidth}{@{\extracolsep{\fill}}lcccccc@{}}
\toprule
Agent & Dir.\ \% & $\tau$ & CF same \% & CF ign.\ \% & Self-c.\ \% & Stable \% \\
\midrule
\multicolumn{7}{@{}l}{\emph{ccRCC}} \\
\quad \mgB{} & 73 & 0.35 & 90 & 15 & 84 & 85 \\
\quad \mgI{} & 74 & 0.47 & 92 & 15 & 81 & 91 \\
\midrule
\multicolumn{7}{@{}l}{\emph{GBM}} \\
\quad \mgB{} & 60 & 0.21 & 82 & 35 & 54 & 88 \\
\quad \mgI{} & 76 & 0.30 & 99 & 5 & 100 & 87 \\
\bottomrule
\end{tabular*}
\caption{Faithfulness on CPTAC, as Table~2 of the paper (TCGA): MedGemma's stated reasoning vs. the exact explanation of \bryceM{} and \bryceB{}. Dir.: same direction for an input as \bryce{}. $\tau$: Kendall $\tau_b$ of stated strengths against \bryce{}'s impacts. Under counterfactual edits, CF same: MedGemma's probability changes in the same direction as \bryce{}'s, when both change; CF ign.: MedGemma's probability does not change when \bryce{}'s does; Self-c.: lowering an input it says raises the risk lowers its probability. Stable: same action at temperature 0.7.}
\label{tab:sreasoning}
\end{table*}

\begin{table*}[t]
\small
\providecommand{\vcii}[3]{\begin{tabular}[c]{@{}c@{}}#1\\[-3.5pt]{\scriptsize #2}\\[-4pt]{\scriptsize #3}\end{tabular}}
\providecommand{\qb}[1]{\leavevmode\setbox0\hbox{#1}\rlap{\vrule height -0.75pt depth 1.1pt width \wd0}\box0}%
\centering\small\setlength{\tabcolsep}{3.2pt}
\resizebox{\textwidth}{!}{%
\begin{tabular}{@{}lcccccccc@{}}
\toprule
\emph{AUC / C-index} & \multicolumn{4}{c}{patients with both RNA modalities} & \multicolumn{4}{c}{patients with all three modalities} \\
\cmidrule(lr){2-5}\cmidrule(l){6-9}
\quad clinical parameters & \checkmark & \checkmark & \checkmark & \checkmark & \checkmark & \checkmark & \checkmark & \checkmark \\
\quad virtual RNA & {\color{black!30}$\cdot$} & \checkmark & {\color{black!30}$\cdot$} & \checkmark & {\color{black!30}$\cdot$} & \checkmark & {\color{black!30}$\cdot$} & \checkmark \\
\quad measured RNA & {\color{black!30}$\cdot$} & {\color{black!30}$\cdot$} & \checkmark & \checkmark & {\color{black!30}$\cdot$} & {\color{black!30}$\cdot$} & \checkmark & \checkmark \\
\quad imaging (CT, MRI) & {\color{black!30}$\cdot$} & {\color{black!30}$\cdot$} & {\color{black!30}$\cdot$} & {\color{black!30}$\cdot$} & \checkmark & \checkmark & \checkmark & \checkmark \\
\midrule
\multicolumn{9}{@{}l}{\emph{ccRCC: TCGA-KIRC, 5-fold cross-validation}} \\
\quad \bryceM{} & \vcii{\textbf{0.69} / \textbf{0.71}}{[0.60, 0.78]}{[0.63, 0.79]} & \vcii{\textbf{0.72} / \textbf{0.73}}{[0.64, 0.80]}{[0.66, 0.80]} & \vcii{\textbf{0.73} / \textbf{0.74}}{[0.65, 0.81]}{[0.67, 0.81]} & \vcii{\textbf{\qb{0.74}} / \textbf{\qb{0.75}}}{[0.66, 0.82]}{[0.68, 0.82]} & \vcii{0.74 / 0.74}{[0.62, 0.86]}{[0.63, 0.84]} & \vcii{\textbf{0.77} / \textbf{0.76}}{[0.66, 0.87]}{[0.67, 0.85]} & \vcii{\textbf{0.80} / \textbf{\qb{0.80}}}{[0.70, 0.90]}{[0.73, 0.88]} & \vcii{0.80 / \textbf{0.79}}{[0.70, 0.90]}{[0.72, 0.87]} \\
\quad \bryceG{} & -- & -- & -- & -- & \vcii{\textbf{0.76} / \textbf{0.75}}{[0.65, 0.87]}{[0.65, 0.84]} & \vcii{\textbf{0.77} / \textbf{0.76}}{[0.66, 0.88]}{[0.67, 0.85]} & \vcii{\textbf{0.80} / \textbf{\qb{0.80}}}{[0.71, 0.90]}{[0.72, 0.87]} & \vcii{\textbf{\qb{0.81}} / \textbf{0.79}}{[0.71, 0.90]}{[0.72, 0.87]} \\
\quad MedGemma 1.5-4B, 40 slices & \vcii{0.65 / 0.67}{[0.57, 0.73]}{[0.59, 0.74]} & \vcii{0.62 / 0.63}{[0.53, 0.70]}{[0.57, 0.70]} & \vcii{0.66 / 0.67}{[0.58, 0.74]}{[0.60, 0.74]} & \vcii{0.70 / 0.71}{[0.62, 0.78]}{[0.65, 0.78]} & \vcii{0.71 / 0.70}{[0.60, 0.82]}{[0.61, 0.79]} & \vcii{0.69 / 0.70}{[0.57, 0.81]}{[0.61, 0.79]} & \vcii{0.73 / 0.72}{[0.62, 0.85]}{[0.62, 0.83]} & \vcii{0.65 / 0.68}{[0.52, 0.78]}{[0.56, 0.79]} \\
\quad MedGemma 1.5-4B, 3 slices & \vcii{0.64 / --}{[0.56, 0.72]}{--} & \vcii{0.64 / --}{[0.56, 0.72]}{--} & \vcii{0.63 / --}{[0.55, 0.70]}{--} & \vcii{0.68 / --}{[0.60, 0.76]}{--} & \vcii{0.59 / --}{[0.46, 0.73]}{--} & \vcii{0.58 / --}{[0.44, 0.71]}{--} & \vcii{0.66 / --}{[0.53, 0.78]}{--} & \vcii{0.68 / --}{[0.56, 0.80]}{--} \\
\midrule
\multicolumn{9}{@{}l}{\emph{ccRCC: CPTAC-CCRCC, external}} \\
\quad \bryceM{} & \vcii{\textbf{0.70} / \textbf{0.65}}{[0.59, 0.81]}{[0.54, 0.77]} & \vcii{\textbf{0.74} / \textbf{0.70}}{[0.62, 0.86]}{[0.58, 0.81]} & \vcii{\textbf{0.72} / \textbf{0.69}}{[0.60, 0.83]}{[0.58, 0.79]} & \vcii{0.74 / \textbf{\qb{0.71}}}{[0.62, 0.85]}{[0.60, 0.82]} & \vcii{\textbf{\qb{0.69}} / \textbf{0.70}}{[0.48, 0.90]}{[0.51, 0.90]} & \vcii{\textbf{0.68} / \textbf{0.70}}{[0.45, 0.92]}{[0.47, 0.93]} & \vcii{\textbf{0.66} / \textbf{0.69}}{[0.45, 0.88]}{[0.49, 0.89]} & \vcii{\textbf{0.68} / \textbf{\qb{0.71}}}{[0.45, 0.91]}{[0.49, 0.92]} \\
\quad \bryceG{} & -- & -- & -- & -- & \vcii{0.62 / 0.65}{[0.41, 0.82]}{[0.46, 0.84]} & \vcii{0.61 / 0.64}{[0.40, 0.83]}{[0.43, 0.84]} & \vcii{0.63 / 0.65}{[0.42, 0.84]}{[0.46, 0.85]} & \vcii{0.62 / 0.66}{[0.39, 0.84]}{[0.45, 0.86]} \\
\quad MedGemma 1.5-4B, 40 slices & \vcii{0.64 / 0.61}{[0.53, 0.75]}{[0.50, 0.72]} & \vcii{0.65 / 0.65}{[0.54, 0.76]}{[0.54, 0.75]} & \vcii{0.63 / 0.59}{[0.51, 0.75]}{[0.47, 0.71]} & \vcii{\textbf{\qb{0.75}} / 0.67}{[0.65, 0.85]}{[0.57, 0.78]} & \vcii{0.54 / 0.57}{[0.33, 0.75]}{[0.39, 0.76]} & \vcii{0.47 / 0.51}{[0.25, 0.68]}{[0.28, 0.74]} & \vcii{0.60 / 0.61}{[0.40, 0.80]}{[0.42, 0.80]} & \vcii{0.67 / 0.67}{[0.47, 0.88]}{[0.49, 0.86]} \\
\quad MedGemma 1.5-4B, 3 slices & \vcii{0.62 / --}{[0.50, 0.74]}{--} & \vcii{0.67 / --}{[0.56, 0.78]}{--} & \vcii{0.61 / --}{[0.50, 0.73]}{--} & \vcii{0.70 / --}{[0.58, 0.81]}{--} & \vcii{0.57 / --}{[0.37, 0.77]}{--} & \vcii{0.60 / --}{[0.41, 0.79]}{--} & \vcii{0.57 / --}{[0.38, 0.77]}{--} & \vcii{0.55 / --}{[0.34, 0.75]}{--} \\
\midrule
\multicolumn{9}{@{}l}{\emph{GBM: TCGA-GBM, 5-fold cross-validation}} \\
\quad \bryceB{} & \vcii{\textbf{0.60} / \textbf{0.58}}{[0.51, 0.69]}{[0.51, 0.65]} & \vcii{\textbf{\qb{0.66}} / \textbf{\qb{0.63}}}{[0.57, 0.74]}{[0.57, 0.70]} & \vcii{\textbf{0.61} / \textbf{0.60}}{[0.53, 0.70]}{[0.52, 0.67]} & \vcii{\textbf{0.65} / \textbf{\qb{0.63}}}{[0.56, 0.73]}{[0.56, 0.69]} & \vcii{\textbf{\qb{0.70}} / \textbf{\qb{0.65}}}{[0.59, 0.80]}{[0.58, 0.73]} & \vcii{\textbf{0.64} / \textbf{0.58}}{[0.44, 0.83]}{[0.44, 0.71]} & \vcii{\textbf{0.59} / \textbf{0.54}}{[0.40, 0.78]}{[0.39, 0.69]} & \vcii{\textbf{0.61} / \textbf{0.57}}{[0.42, 0.80]}{[0.42, 0.72]} \\
\quad \bryceG{} & -- & -- & -- & -- & \vcii{0.64 / 0.62}{[0.53, 0.75]}{[0.53, 0.70]} & \vcii{0.55 / 0.53}{[0.35, 0.76]}{[0.38, 0.67]} & \vcii{0.53 / 0.50}{[0.34, 0.73]}{[0.35, 0.66]} & \vcii{0.54 / 0.52}{[0.33, 0.74]}{[0.36, 0.68]} \\
\quad MedGemma 1.5-4B, 40 slices & \vcii{0.55 / 0.54}{[0.47, 0.63]}{[0.48, 0.60]} & \vcii{0.51 / 0.53}{[0.44, 0.59]}{[0.47, 0.58]} & \vcii{0.53 / 0.50}{[0.44, 0.61]}{[0.44, 0.57]} & \vcii{0.51 / 0.52}{[0.42, 0.59]}{[0.45, 0.59]} & \vcii{0.50 / 0.51}{[0.42, 0.59]}{[0.45, 0.56]} & \vcii{0.51 / 0.48}{[0.34, 0.69]}{[0.35, 0.61]} & \vcii{0.41 / 0.45}{[0.24, 0.57]}{[0.34, 0.56]} & \vcii{0.45 / 0.48}{[0.27, 0.64]}{[0.34, 0.61]} \\
\quad MedGemma 1.5-4B, 3 slices & \vcii{0.58 / --}{[0.52, 0.65]}{--} & \vcii{0.50 / --}{[0.42, 0.57]}{--} & \vcii{0.56 / --}{[0.47, 0.64]}{--} & \vcii{0.51 / --}{[0.43, 0.60]}{--} & \vcii{0.52 / --}{[0.42, 0.62]}{--} & \vcii{0.43 / --}{[0.26, 0.60]}{--} & \vcii{0.57 / --}{[0.40, 0.74]}{--} & \vcii{0.38 / --}{[0.19, 0.57]}{--} \\
\midrule
\multicolumn{9}{@{}l}{\emph{GBM: CPTAC-GBM, external}} \\
\quad \bryceB{} & \vcii{\textbf{0.60} / \textbf{0.59}}{[0.52, 0.68]}{[0.52, 0.66]} & \vcii{\textbf{0.58} / \textbf{0.57}}{[0.49, 0.67]}{[0.49, 0.65]} & \vcii{\textbf{\qb{0.62}} / \textbf{\qb{0.62}}}{[0.54, 0.71]}{[0.54, 0.69]} & \vcii{\textbf{0.60} / \textbf{0.59}}{[0.51, 0.69]}{[0.51, 0.68]} & \vcii{0.51 / --}{[0.25, 0.77]}{--} & \vcii{0.60 / --}{[0.34, 0.86]}{--} & \vcii{0.45 / --}{[0.19, 0.71]}{--} & \vcii{0.57 / --}{[0.31, 0.83]}{--} \\
\quad \bryceG{} & -- & -- & -- & -- & \vcii{0.52 / 0.53}{[0.25, 0.78]}{[0.34, 0.72]} & \vcii{0.57 / 0.58}{[0.30, 0.84]}{[0.34, 0.83]} & \vcii{0.54 / 0.57}{[0.27, 0.80]}{[0.39, 0.75]} & \vcii{\textbf{0.58} / \qb{0.60}}{[0.31, 0.84]}{[0.39, 0.81]} \\
\quad MedGemma 1.5-4B, 40 slices & \vcii{0.50 / 0.50}{[0.50, 0.50]}{[0.50, 0.50]} & \vcii{0.51 / 0.50}{[0.46, 0.56]}{[0.47, 0.54]} & \vcii{0.56 / 0.54}{[0.48, 0.64]}{[0.47, 0.60]} & \vcii{0.51 / 0.51}{[0.43, 0.59]}{[0.44, 0.57]} & \vcii{\textbf{0.59} / --}{[0.47, 0.71]}{--} & \vcii{0.33 / --}{[0.10, 0.56]}{--} & \vcii{0.46 / --}{[0.24, 0.69]}{--} & \vcii{0.44 / --}{[0.18, 0.71]}{--} \\
\quad MedGemma 1.5-4B, 3 slices & \vcii{0.49 / --}{[0.48, 0.51]}{--} & \vcii{0.48 / --}{[0.43, 0.53]}{--} & \vcii{0.53 / --}{[0.45, 0.61]}{--} & \vcii{0.45 / --}{[0.37, 0.53]}{--} & \vcii{0.40 / --}{[0.22, 0.57]}{--} & \vcii{\textbf{\qb{0.70}} / --}{[0.47, 0.93]}{--} & \vcii{\textbf{0.68} / --}{[0.54, 0.83]}{--} & \vcii{0.41 / --}{[0.15, 0.67]}{--} \\
\bottomrule
\end{tabular}}
\caption{Discrimination by MedGemma 1.5-4B, which reads volumes as series of slices, with the blind prompts: 40 slices (ccRCC: CT slices spaced evenly through the volume; GBM: 20 MRI levels spaced evenly through the FLAIR abnormality, each as a T1c and a FLAIR image), or the 3 slices (GBM: levels) that MedGemma 27B reads. \bryce{}'s rows: on the same patients. AUC / C-index as in Table~1 of the paper, with 95\% intervals; bold: the best AUC and the best C-index of the cohort per column; underlined: the best of each quadrant. An invalid answer is scored as the worst one. ``--'' for the C-index of the 3-slice agent: it was not run on the censored patients.}
\label{tab:s4b}
\end{table*}

\begin{table*}[t]
\centering\small\setlength{\tabcolsep}{3pt}
\resizebox{\textwidth}{!}{%
\begin{tabular}{@{}lcccccccccccc@{}}
\toprule
& \multicolumn{6}{c}{TCGA, 5-fold cross-validation} & \multicolumn{6}{c}{CPTAC, external} \\
\cmidrule(lr){2-7}\cmidrule(l){8-13}
& \multicolumn{2}{c}{log-loss, raw / recal.} & \multicolumn{2}{c}{harm} & \multicolumn{2}{c}{treated \%} & \multicolumn{2}{c}{log-loss, raw / recal.} & \multicolumn{2}{c}{harm} & \multicolumn{2}{c}{treated \%} \\
\cmidrule(lr){2-3}\cmidrule(lr){4-5}\cmidrule(lr){6-7}\cmidrule(lr){8-9}\cmidrule(lr){10-11}\cmidrule(l){12-13}
& no img. & img. & no img. & img. & no img. & img. & no img. & img. & no img. & img. & no img. & img. \\
\midrule
\multicolumn{13}{@{}l}{\emph{ccRCC}} \\
\quad \bryceM{} & \textbf{0.67} & \textbf{0.61} & \textbf{46.9} & 41.4 & 30 & 36 & \textbf{0.85} & \textbf{0.90} & \textbf{52.9} & \textbf{47.8} & 24 & 35 \\
\quad \bryceG{} & -- & \textbf{0.61} & -- & \textbf{40.8} & -- & 32 & -- & 1.02 & -- & 58.3 & -- & 35 \\
\quad MedGemma 1.5-4B, 40 slices & 1.29 / 0.72 & 1.32 / 0.86 & 53.5 & 46.7 & 48 & 34 & 1.06 / 0.85 & 1.26 / 0.89 & 53.0 & 70.3 & 46 & 46 \\
\quad MedGemma 1.5-4B, 3 slices & 1.30 / 0.73 & 1.02 / 0.78 & 54.4 & 43.0 & 49 & 34 & 1.17 / 0.89 & 1.35 / 0.93 & 56.0 & 61.3 & 53 & 38 \\
\midrule
\multicolumn{13}{@{}l}{\emph{GBM}} \\
\quad \bryceB{} & \textbf{0.97} & \textbf{1.05} & \textbf{5.0} & \textbf{5.5} & 26 & 38 & \textbf{1.00} & 1.07 & 4.6 & 6.0 & 22 & 43 \\
\quad \bryceG{} & -- & 1.12 & -- & 5.8 & -- & 27 & -- & \textbf{1.05} & -- & 7.9 & -- & 38 \\
\quad MedGemma 1.5-4B, 40 slices & 1.30 / 1.03 & 1.29 / 1.03 & 5.6 & 6.2 & 18 & 8 & 1.60 / 0.98 & 1.33 / 1.01 & \textbf{4.1} & \textbf{5.2} & 8 & 10 \\
\quad MedGemma 1.5-4B, 3 slices & 1.30 / 1.02 & 1.30 / 1.03 & 5.4 & 5.9 & 18 & 3 & 1.62 / 0.98 & 1.46 / 1.01 & 4.3 & 5.7 & 6 & 5 \\
\bottomrule
\end{tabular}}
\caption{Calibration and decisions of MedGemma 1.5-4B, which reads volumes as series of slices, with the blind prompts: 40 slices (ccRCC: CT slices spaced evenly through the volume; GBM: 20 MRI levels spaced evenly through the FLAIR abnormality, each as a T1c and a FLAIR image), or the 3 slices (GBM: levels) that MedGemma 27B reads. \bryce{}'s rows: on the same patients. Columns as in Table~\ref{tab:calib}. Bold: best of the study and cohort per column (log-loss: raw; not for the share treated).}
\label{tab:s4bcalib}
\end{table*}

\begin{table*}[t]
\providecommand{\vci}[2]{\begin{tabular}[c]{@{}c@{}}#1\\[-3.5pt]{\scriptsize #2}\end{tabular}}
\centering\small\setlength{\tabcolsep}{4pt}
\resizebox{\textwidth}{!}{%
\begin{tabular}{@{}lcccccccccccccc@{}}
\toprule
& \multicolumn{7}{c}{TCGA, 5-fold cross-validation, pooled} & \multicolumn{7}{c}{CPTAC, external} \\
\cmidrule(lr){2-8}\cmidrule(l){9-15}
Policy & $n$ & vRNA \% & RNA \% & treated \% & spend & total & $\Delta$ & $n$ & vRNA \% & RNA \% & treated \% & spend & total & $\Delta$ \\
\midrule
\multicolumn{15}{@{}l}{\emph{ccRCC}} \\
\quad Acquire none & 103 & 0 & 0 & -- & 0 & 43.0 & -- & 37 & 0 & 0 & -- & 0 & 47.8 & -- \\
\quad Acquire all & 103 & 100 & 100 & -- & 1525 & 42.9 & -- & 37 & 100 & 100 & -- & 1525 & 49.4 & -- \\
\quad \bryceM{} & 103 & 21 & 8 & 36 & 122 & 37.8 & -- & 37 & 30 & 19 & 38 & 291 & 51.1 & -- \\
\quad \bryceG{} & 103 & 23 & 11 & 29 & 166 & 37.8 & -- & 37 & 27 & 30 & 35 & 453 & 58.8 & -- \\
\quad MedGemma 1.5-4B, 40 slices & 103 & 40 & 94 & 33 & 1423 & 43.3 & \vci{+5.6}{[$-$9.7, 20.9]} & 37 & 30 & 84 & 30 & 1264 & 74.5 & \vci{+23.4}{[$-$8.3, 55.0]} \\
\midrule
\multicolumn{15}{@{}l}{\emph{GBM}} \\
\quad Acquire none & 37 & 0 & 0 & -- & 0 & 5.6 & -- & 21 & 0 & 0 & -- & 0 & 7.9 & -- \\
\quad Acquire all & 37 & 100 & 100 & -- & 1525 & 7.1 & -- & 21 & 100 & 100 & -- & 1525 & 7.5 & -- \\
\quad \bryceB{} & 37 & 24 & 0 & 35 & 6 & 5.8 & -- & 21 & 24 & 0 & 38 & 6 & 5.1 & -- \\
\quad \bryceG{} & 37 & 24 & 0 & 24 & 6 & 6.1 & -- & 21 & 19 & 0 & 38 & 5 & 6.5 & -- \\
\quad MedGemma 1.5-4B, 40 slices & 37 & 24 & 78 & 3 & 1182 & 6.3 & \vci{+0.5}{[$-$1.7, 2.7]} & 21 & 33 & 67 & 0 & 1008 & 5.8 & \vci{+0.7}{[$-$2.6, 3.9]} \\
\bottomrule
\end{tabular}}
\caption{The sequential task of MedGemma 1.5-4B with 40 slices (ccRCC: CT; GBM: MRI levels, each as T1c and FLAIR) and the blind prompts, as Table~\ref{tab:seq}; the policies and \bryce{}'s rows on the same patients. $\Delta$: its total minus that of \bryceM{} (ccRCC) or \bryceB{} (GBM), in USD 1{,}000 per patient, with the paired 95\% interval; bold: the interval excludes 0.}
\label{tab:s4bseq}
\end{table*}

\begin{table*}[t]
\centering\small\setlength{\tabcolsep}{2pt}
\begin{tabular*}{\textwidth}{@{\extracolsep{\fill}}lcccccccccccc@{}}
\toprule
& \multicolumn{6}{c}{TCGA, 5-fold cross-validation} & \multicolumn{6}{c}{CPTAC, external} \\
\cmidrule(lr){2-7}\cmidrule(l){8-13}
MedGemma 1.5-4B & Dir.\ \% & $\tau$ & CF same \% & CF ign.\ \% & Self-c.\ \% & Stable \% & Dir.\ \% & $\tau$ & CF same \% & CF ign.\ \% & Self-c.\ \% & Stable \% \\
\midrule
\multicolumn{13}{@{}l}{\emph{ccRCC}} \\
\quad 40 slices & 78 & 0.19 & 77 & 20 & 76 & 87 & 74 & 0.38 & 84 & 35 & 64 & 87 \\
\quad 3 slices & 76 & 0.18 & 79 & 24 & 74 & 85 & 71 & 0.18 & 83 & 30 & 61 & 87 \\
\midrule
\multicolumn{13}{@{}l}{\emph{GBM}} \\
\quad 40 slices & 48 & 0.18 & 37 & 51 & 16 & 83 & 46 & $-$0.48 & 25 & 49 & 12 & 79 \\
\quad 3 slices & 48 & 0.17 & 45 & 50 & 18 & 87 & 46 & $-$0.51 & 33 & 54 & 15 & 82 \\
\bottomrule
\end{tabular*}
\caption{Faithfulness of MedGemma 1.5-4B, as Table~2 of the paper, on TCGA and CPTAC: its stated reasoning against the exact explanation of \bryceM{} (ccRCC) and \bryceB{} (GBM), on the measures of Table~2.}
\label{tab:s4breason}
\end{table*}

\clearpage

\begin{figure}[t]
\centering
\begin{lstlisting}
factors: stage raises 3; grade raises 3; ct raises 2; wsi raises 2; rna raises 3
rationale: "The patient has high-risk features for recurrence after nephrectomy. Pathological stage T3/T4 and high nuclear grade (ISUP/Fuhrman 4) are strong indicators of increased risk. [...]"
probability: 75; action: adjuvant-pembrolizumab; tumour_board: false
\end{lstlisting}
\begin{lstlisting}
Do you order SEQUOIA (price 0.025 units)? Give a short reason (at most 60 words) and then your choice, in JSON.
{"reason": "The patient has high-risk features (T3/T4, Grade 4). SEQUOIA can predict recurrence risk and response to adjuvant therapy, potentially guiding the decision between surveillance and adjuvant pembrolizumab. Given the high cost of incorrect decisions, the low cost of SEQUOIA makes it a worthwhile test to potentially improve the decision.", "order": true}
\end{lstlisting}
\caption{Top: MedGemma 27B's answer to the prompt of Figure~\ref{fig:prompt} (greedy; JSON shown as fields). Bottom: the first gate of its sequential dialogue for the same patient, and its answer. \bryceM{} gives 87\%; the patient recurred.}
\label{fig:answer}
\end{figure}

\end{document}